\documentclass{article}
\usepackage[T1]{fontenc}

\PassOptionsToPackage{table,dvipsnames}{xcolor}

\usepackage{microtype}
\usepackage{graphicx}
\usepackage{subcaption}
\usepackage{booktabs}
\usepackage{tabularx}
\usepackage{multirow}
\usepackage{array}
\usepackage{makecell}
\usepackage{placeins}
\usepackage{enumitem}
\usepackage{xspace}
\usepackage{tikz}
\usetikzlibrary{arrows.meta,positioning,fit,calc,backgrounds}

\usepackage{hyperref}

\usepackage[preprint]{icml2027}
\renewcommand{\today}{December 18, 2026}
\hypersetup{pdfsubject={Preprint},pdftitle={iPFN: Prior-Fitted Networks for Individualized and Average Causal Effect Estimation under Network Interference}}

\usepackage{amsmath}
\usepackage{amssymb}
\usepackage{mathtools}
\usepackage{amsthm}
\usepackage{bm}

\usepackage[capitalize,noabbrev]{cleveref}

\theoremstyle{plain}
\newtheorem{theorem}{Theorem}[section]
\newtheorem{proposition}[theorem]{Proposition}

\theoremstyle{definition}

\newtheorem{assumption}[theorem]{Assumption}
\theoremstyle{remark}

\newcolumntype{Y}{>{\raggedright\arraybackslash}X}
\newcolumntype{C}[1]{>{\centering\arraybackslash}p{#1}}
\newcommand{\ipfn}{iPFN\xspace}

\newcommand{\ind}{\mathbb{I}}
\newcommand{\E}{\mathbb{E}}

\newcommand{\R}{\mathbb{R}}
\newcommand{\cN}{\mathcal{N}}
\newcommand{\cK}{\mathcal{K}}
\newcommand{\cE}{\mathcal{E}}

\newcommand{\vect}[1]{\bm{#1}}

\setlist[itemize]{leftmargin=1.35em,itemsep=0.15em,topsep=0.25em}
\setlist[enumerate]{leftmargin=1.5em,itemsep=0.15em,topsep=0.25em}
\allowdisplaybreaks[2]

\icmltitlerunning{iPFN: Individual Treatment Effects under Network Interference}

\begin{document}

\twocolumn[
  \icmltitle{iPFN: Prior-Fitted Networks for Individualized and Average\texorpdfstring{\\}{ }
    Causal Effect Estimation under Network Interference}

  \icmlsetsymbol{corresponding}{\textdagger}
  \begin{icmlauthorlist}
    \icmlauthor{Chengdong Xu}{sufe}
    \icmlauthor{Zhiyi Huang}{sufe}
    \icmlauthor{Suo Li}{sufe}
    \icmlauthor{Jiayi Xiang}{sufe}
    \icmlauthor{Fang Kong}{sustech}\par\smallskip
    \icmlauthor{Yiyan Huang}{gbu}
    \icmlauthor{Chengchun Shi}{lse,corresponding}
    \icmlauthor{Zhiheng Zhang}{sufe,corresponding}
    \icmlauthor{Ting Li}{sufe,corresponding}
  \end{icmlauthorlist}

  \icmlaffiliation{sufe}{Shanghai University of Finance and Economics, China}
  \icmlaffiliation{sustech}{Southern University of Science and Technology, China}
  \icmlaffiliation{gbu}{Great Bay University, China}
  \icmlaffiliation{lse}{London School of Economics and Political Science, UK}

  \icmlcorrespondingauthor{\newline\mbox{Chengchun Shi}}{\mbox{\href{mailto:c.shi7@lse.ac.uk}{c.shi7@lse.ac.uk}}}
  \icmlcorrespondingauthor{\newline\mbox{Zhiheng Zhang}}{\mbox{\href{mailto:zhangzhiheng@mail.shufe.edu.cn}{zhangzhiheng@mail.shufe.edu.cn}}}
  \icmlcorrespondingauthor{\newline\mbox{Ting Li}}{\mbox{\href{mailto:tingli@mail.shufe.edu.cn}{tingli@mail.shufe.edu.cn}}}

  \icmlkeywords{Causal Inference, Network Interference, Prior-Data Fitted Networks, Amortized Inference, Spillover Effects, ICML}

  \vskip 0.3in
]

\printAffiliationsAndNotice{\raggedright\textsuperscript{\textdagger}\,Co-corresponding authors.\ }

\begin{abstract}
Accurate estimates of individual treatment effects help decision makers identify who benefits from an intervention and allocate limited resources. Under network interference, however, an individual's outcome can depend on treatments assigned to others. Modeling these dependencies and individual responses often requires substantial domain knowledge and statistical expertise. We introduce iPFN, a prior-fitted network for estimating individual and average causal effects under network interference. Combining Bayesian causal inference with pretraining on simulated network experiments, iPFN learns to map experimental data directly to causal effects. A single posterior update estimates direct, spillover and total effects for every individual and their corresponding population averages, without retraining or tuning on the target network. We analyze prediction risk and characterize when individual predictions improve on a common estimate. Extensive experiments show that iPFN accurately estimates individual causal effects across diverse network structures and interference mechanisms, demonstrating the ability of prior-fitted networks to generalize across complex network experiments.
\end{abstract}

\section{Introduction}
\label{sec:introduction}

Accurate estimates of individual treatment effects (ITEs) are essential for personalized decisions and targeted interventions in precision medicine, public policy, marketing and the digital economy. The same intervention can have markedly different, even opposite, effects on different individuals. Quantifying this heterogeneity helps decision-makers identify likely beneficiaries, tailor interventions and assess the value of each option for a given individual. When interventions are costly or resources are scarce, accurate ITE estimates are particularly important for allocating resources efficiently, making interventions more effective and increasing social welfare \citep{kitagawa2018who}. In practice, social ties, economic activity and geographic proximity often connect individuals in complex networks. Treating one individual may then affect the outcomes of others, a phenomenon known as network interference \citep{hudgens2008toward}.

Network interference complicates ITE estimation. A fundamental challenge in causal inference is that we cannot simultaneously observe an individual's potential outcomes under different treatments \citep{holland1986statistics}. Under interference, these outcomes depend on the treatment assignments of both the individual and others. Even if interference is limited to immediate neighbors, an individual with $d$ neighbors has $2^{d+1}$ possible local assignments under binary treatment. A single experiment reveals the outcome under only one assignment. This exponential growth in the intervention space and heterogeneity in individual responses make ITEs difficult to estimate accurately \citep{lu2026individualized}.

Several methods estimate individual causal effects under network interference. HyperSCI uses hypergraph neural networks \citep{ma2022learning}, TNet combines doubly robust estimation with targeted learning \citep{chen2024doubly}, and HINet learns interference patterns without a prespecified exposure mapping \citep{caljon2026hinet}. \citet{lu2026individualized} extended ITE estimation to high-dimensional combinatorial treatments. These methods rely to varying degrees on structural assumptions about interference mechanisms and individual responses. Assessing whether these assumptions are reasonable and choosing or designing an appropriate estimator often require substantial domain knowledge and statistical modeling expertise.

Prior-data fitted networks (PFNs) offer a new approach to this modeling challenge. \citet{muller2022pfn} introduced PFNs, which learn to map observed data to approximate posterior predictive distributions through pretraining on many simulated datasets drawn from a specified prior. \citet{hollmann2025tabpfn} developed TabPFN for tabular classification and regression. The same pretrained model can be applied directly to different tabular datasets, achieving high predictive accuracy on small samples while substantially reducing the need for model selection, training and hyperparameter tuning.

These advances have inspired applications of PFNs to causal inference. CausalPFN estimates conditional average treatment effects and average treatment effects (ATEs) \citep{balazadeh2025causalpfn}, Do-PFN predicts interventional outcome distributions \citep{robertson2025dopfn}, and CausalFM supports multiple causal identification strategies \citep{ma2026causalfm}. \citet{danisman2026joint} explored using PFNs to estimate ITE distributions. These studies focus primarily on settings without interference between individuals. How to estimate ITEs with PFNs across different forms of network interference remains an open question.

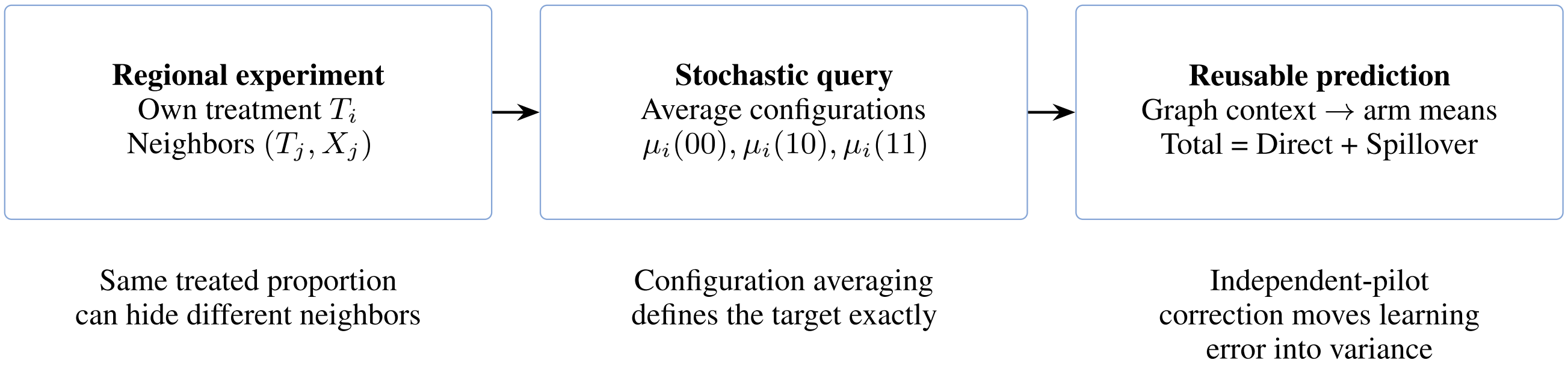
\begin{figure*}[!t]
\centering

\resizebox{\linewidth}{!}{%
\begin{tikzpicture}[
    >=Stealth,
    every node/.style={font=\small},
    box/.style={
        draw=NavyBlue!50,
        rounded corners=2pt,
        align=flush center,
        text width=46mm,
        minimum height=22mm,
        inner xsep=2mm,
        inner ysep=2mm
    },
    note/.style={
        align=flush center,
        text width=44mm,
        anchor=north,
        inner sep=0pt
    }
]

\node[box] (r) at (0,0) {
    \textbf{Regional experiment}\\
    Own treatment $T_i$\\
    Neighbors $(T_j,X_j)$
};

\node[box] (q) at (5.5,0) {
    \textbf{Stochastic query}\\
    Average configurations\\
    $\mu_i(00),\mu_i(10),\mu_i(11)$
};

\node[box] (p) at (11,0) {
    \textbf{Reusable prediction}\\
    Graph context $\to$ arm means\\
    Total = Direct + Spillover
};

\draw[->,thick] (r.east) -- (q.west);
\draw[->,thick] (q.east) -- (p.west);

\node[note] at ([yshift=-5mm]r.south) {
    Same treated proportion\\
    can hide different neighbors
};

\node[note] at ([yshift=-5mm]q.south) {
    Configuration averaging\\
    defines the target exactly
};

\node[note] at ([yshift=-5mm]p.south) {
    Independent-pilot\\
    correction moves learning\\
    error into variance
};

\end{tikzpicture}%
}

\caption{\textbf{From a regional experiment to individual effects.} Assignments with the same treated proportion can involve different neighbors. Averaging over assignments within each exposure state defines the intervention means. Direct and spillover effects share an intermediate arm, so they sum to the total effect.}
\label{fig:overview}

\end{figure*}

To address this question, we introduce \textbf{iPFN} (Interference Prior-Fitted Network), a pretrained model for estimating individual and average causal effects under network interference. By pretraining on many simulated experiments with diverse network structures, interference mechanisms and individual responses, \ipfn learns to map network experiment data to causal effects. In a new randomized network experiment, \ipfn uses the network structure, individual covariates, treatment assignments and observed outcomes to estimate direct, spillover and total effects for every individual, along with the corresponding ATEs (Figure~\ref{fig:overview}). It requires no further model selection, training or hyperparameter tuning on the target network.

Our contributions are threefold.
\begin{enumerate}
\item \textbf{iPFN.} We propose a pretrained framework that uses prior information learned from simulated network experiments to estimate individual causal effects in new experiments. Deriving all three effects from shared intervention means ensures that the direct and spillover effects sum to the total effect.

\item \textbf{Empirical evaluation.} We assess accuracy, generalization and computational efficiency in synthetic and semi-synthetic experiments varying interference mechanisms, network structures and observation budgets. Across seven families of general networks, \ipfn achieves the lowest root mean squared error (RMSE) in eight of nine pooled ITE comparisons. In the partial interference and bipartite network settings, the same pretrained model achieves the lowest RMSE in all 18 pooled comparisons against five competing methods.

\item \textbf{Theoretical analysis.} We formally define individual and average causal effects under network interference, analyze ITE prediction risk and characterize the reduction in error from individualized predictions. When treatment assignment probabilities are known, an independent pilot experiment is available and all outcomes are observed, we prove that a corrected estimator of average causal effects is unbiased and derive an error bound for it.
\end{enumerate}
\section{Related Work}
\label{sec:related}

\paragraph{Exposure and individual effects.}
Direct and indirect effects depend on the allocation of treatments \citep{hudgens2008toward,aronow2017estimating}. We use exposure to define contrasts and allow responses to vary within exposure groups \citep{savje2024exposure}. HINet allows responses to depend on which neighbors receive treatment \citep{caljon2026hinet}. We average the fitted response analytically within each group.

\paragraph{In-context causal inference.}
CausalPFN estimates effects under ignorability \citep{balazadeh2025causalpfn}. We adapt it to estimate a direct effect by adding exposure as a covariate and comparing treated and untreated predictions at low exposure. The exposure indicator alone does not distinguish which neighbors received treatment. Do-PFN predicts interventional outcomes from observations \citep{robertson2025dopfn}, and CausalFM studies priors for several identification strategies \citep{ma2026causalfm}.

\paragraph{What transfers to a new experiment?}
Regression adjustment \citep{gao2025causal}, local configurations \citep{lu2026individualized} and neural estimators \citep{ma2022learning,chen2024doubly} use variation within a network. Like ALPaCA \citep{harrison2020alpaca}, \ipfn learns features and a prior for Bayesian linear regression across tasks. Our kernel controls share the analytic intervention queries and use fixed kernel maps (Appendix~\ref{app:adapters}). In \ipfn, we train the neighborhood encoder jointly with the coefficient prior. A new experiment updates the posterior while the encoder and prior stay fixed.
\section{Problem Setup}
\label{sec:Problem_setup}
Before specifying the estimator, we distinguish the interference
mechanism from the causal quantity to be estimated. This distinction
matters because an exposure group can define an intervention target
without fully describing how neighbors affect outcomes.
\subsection{Network interference and target effects}
\label{subsec:setup_and_target}
Consider a finite population of $N$ units connected by an undirected
network $G=(V,A)$, where $V=[N]$, $A\in\{0,1\}^{N\times N}$ is
symmetric, and $A_{ii}=0$. The neighborhood and degree of unit $i$
are $\cN(i)=\{j:A_{ij}=1\}$ and $d_i=\sum_j A_{ij}$.
Each unit has pre-treatment covariates $X_i\in\R^p$ and receives
treatment $T_i\in\{0,1\}$. Let $K_i=\sum_j A_{ij}T_j$ and
$E_i(\vect T)=K_i/d_i$ denote its treated-neighbor count and
proportion, respectively. The exposure support is
$\cE_i=\{0,1/d_i,\ldots,1\}$. We exclude isolated nodes so that
$E_i$ is well defined.

\begin{assumption}[Local configuration interference and consistency]
\label{assumption:exposure-mapping}\label{assumption:consistency}
There is a fixed noise-free response $y_i(t_i,\vect t_{\mathcal N(i)})$ for each unit, and $Y_i^{\rm obs}=y_i(T_i,\vect T_{\mathcal N(i)})+\epsilon_i$. Treatments and the graph are well defined under intervention. Conditional on the graph, covariates, and full assignment, $\E\epsilon_i=0$. The primary simulation uses independent Gaussian disturbances and independent Bernoulli assignments.
\end{assumption}
The assumption restricts interference to one hop and permits dependence on which neighbors are treated. A sufficient proportion-exposure mapping is a special case.

\begin{assumption}[Positivity on the intervention support]
\label{assumption:positivity}
Every assignment given positive weight by a target intervention has positive
probability under $P_T(\cdot\mid A,X)$. Each treatment--exposure event
used to define a conditional intervention has positive probability
conditional on $(A,X)$.
\end{assumption}

For the synthetic experiments, treatment is assigned
independently as $T_i\sim\operatorname{Bernoulli}(p_T)$ with
$p_T=1/2$, independently of potential outcomes conditional on
$(A,X)$. We use this same Bernoulli policy to define the
reference exposure interventions. We define comparable low- and
high-exposure interventions through a strict-majority indicator
\begin{equation}
  \begin{aligned}
  S_i&=\ind\{K_i>\lfloor d_i/2\rfloor\},\\
  \cK_i^0&=\{0,\ldots,\lfloor d_i/2\rfloor\},\\
  \cK_i^1&=\{\lfloor d_i/2\rfloor+1,\ldots,d_i\}.
  \end{aligned}
  \label{eq:majority-arm}
\end{equation}

Under independent Bernoulli assignment,
$K_i\sim\mathrm{Binomial}(d_i,p_T)$.
Within exposure level $s$, we weight each attainable count
by its conditional assignment probability,
\begin{equation}
  \begin{aligned}
  q_{ik}(s)&=\Pr(K_i=k\mid S_i=s)\\
  &=\frac{\binom{d_i}{k}p_T^k(1-p_T)^{d_i-k}}
  {\sum_{\ell\in\cK_i^s}\binom{d_i}{\ell}
    p_T^\ell(1-p_T)^{d_i-\ell}},
  \quad k\in\cK_i^s.
  \end{aligned}
  \label{eq:conditional-count-weight}
\end{equation}

To accommodate configuration-dependent interference, define
$m_i^0(t,k/d_i)$ as the noise-free expected outcome conditional on
own treatment $t$ and exactly $k$ treated neighbors under the
reference policy. This expectation averages over all neighbor
assignments with that count, which are equally likely under
independent Bernoulli assignment. The integrated state mean is
\begin{equation}
  \mu_i(t,s)
  =
  \sum_{k\in\cK_i^s}
  q_{ik}(s)m_i^0\left(t,\frac{k}{d_i}\right).
  \label{eq:design-integrated-outcome}
\end{equation}
Thus, each exposure arm averages over both attainable counts
and the corresponding treatment configurations.

The individual contrasts are
\begin{align}
\tau_i^{\rm Direct}&=\mu_i(1,0)-\mu_i(0,0),\label{eq:direct-ite}\\
\tau_i^{\rm Spillover}&=\mu_i(1,1)-\mu_i(1,0),\label{eq:spillover-ite}\\
\tau_i^{\rm Total}&=\mu_i(1,1)-\mu_i(0,0).\label{eq:total-ite}
\end{align}
Here spillover is the exposure contrast among treated focal units. It differs from the spillover contrast among untreated units when own treatment interacts with exposure.

For effect type $r$, the population-average contrast is
$\tau^r=N^{-1}\sum_{i=1}^N\tau_i^r$.
We refer to the individual and population-average contrasts
as ITEs and ATEs, respectively.

For arm $a=(t,s)$, write $I_i(a)=\ind\{(T_i,S_i)=a\}$ and $\pi_i(a)=\Pr(I_i(a)=1\mid A,X)$. Appendix~\ref{app:propensity} gives these probabilities. Table~\ref{tab:notation} summarizes the notation.

\begin{table*}[t]\centering\small\caption{Principal notation and its statistical role.}\label{tab:notation}
\renewcommand{\arraystretch}{1.08}
\begin{tabularx}{\linewidth}{lX}\toprule
Symbol & Meaning\\\midrule
$A,X,N,d_i$ & Fixed network, pre-intervention covariates, population size, and degree\\
$T_i,K_i,E_i,S_i$ & Own treatment, treated-neighbor count, proportion, and majority arm\\
$y_i(t,v),m_i^0(t,e)$ & Configuration response and its conditional count average\\
$q_{ik}(s),\pi_i(t,s)$ & Within-arm count weights and joint state probabilities\\
$\mu_i(t,s),\tau_i^r,\tau^r$ & Stochastic arm mean, individual contrast, and population contrast\\
$H,g_i,\bar\pi_i$ & Independent pilot, fixed arm surrogate, and candidate propensity\\
$\Delta_N,D_N,v_N$ & Network degree, score-dependency degree, and sum variance\\\bottomrule
\end{tabularx}\end{table*}
\section{Graph-environment prior fitting and factual adaptation}
\label{sec:method}
The four stochastic queries in Section~\ref{sec:Problem_setup} require a common response model. Offline, \ipfn learns a graph-environment representation and a proper Gaussian coefficient prior. Online, it updates coefficients using only the observed outcomes and evaluates all four arms for every node.

\subsection{Full-network covariates and limited outcome observations}
Let $O\subseteq[N]$ be the set of nodes with observed outcomes and let $m=|O|$. The factual input is $(X,A,\vect T,O,Y_O)$, where $X\in\R^{N\times p}$ with $p\leq20$ and $Y_O=(Y_i^{\rm obs})_{i\in O}\in\R^m$.
We observe all covariates, edges, and treatment assignments. We sample $O$ uniformly before assignment and noise, independently of the mechanism. Only $Y_O$ enters the update, but predictions cover all $N$ nodes.

Write $W=\operatorname{diag}(d_i)^{-1}A$. Centering, scaling, and a two-dimensional projection fitted on the training mechanisms yield $z_i\in\R^2$ using the $p$ active coordinates. Define
\begin{align}
 H_5(z_i)&=\left(z_{i1},z_{i2},\frac{z_{i1}^2-1}{\sqrt2},z_{i1}z_{i2},\frac{z_{i2}^2-1}{\sqrt2}\right),\nonumber\\
 u_i&=[H_5(z_i),(Wz)_i,(W^2z)_i,\bar z,\log(1+d_i)],\label{eq:j-environment}\\
 h_i^{\rm enc}&=\tanh\{B_2\tanh(B_1u_i+b_1)+b_2\}\in\R^3,\nonumber
\end{align}
where $u_i\in\R^{12}$, the hidden width is 64 and $\bar z=N^{-1}\sum_i z_i$. These are pretreatment features. Two-hop covariate summaries represent environment heterogeneity and do not impose two-hop treatment interference. A parallel raw-covariate branch retains all 20 coordinates, padding shorter inputs with zeros. The learned and raw branches have separate coefficient priors.

\subsection{A shared dictionary for factual and stochastic-arm responses}
For either representation $v_i=h_i^{\rm enc}$ or $v_i=X_i$, let $\bar v_i=(Wv)_i$ and $j_i(\vect T)=(W(\vect T\odot v))_i$. The working response dictionary is
\begin{equation}
 \begin{aligned}
 f_i(t,e,j)=\bigl[&1,v_i,\bar v_i,t(1,v_i),\\
                   &e(1,v_i),te(1,v_i),j,tj\bigr].
 \end{aligned}
 \label{eq:j-dictionary}
\end{equation}
Its dimension is 25 for the learned representation and 144 for the raw branch. We form factual rows using $(T_i,E_i(\vect T),j_i(\vect T))$ on the full network, then select the rows in $O$.

Let $e_{is}=\E(E_i\mid S_i=s)$ under the reference Bernoulli policy. Conditional exchangeability of neighbor assignments gives
$\E(j_i\mid S_i=s)=e_{is}\bar v_i$. The query row for arm $a=(t,s)$ is therefore
\begin{equation}
 \vect q_i(a)=f_i(t,e_{is},e_{is}\bar v_i).
 \label{eq:j-query}
\end{equation}
This integration is exact for the working dictionary, which is linear in exposure and the gated neighbor summary. Approximation to a general configuration response is measured empirically. All query rows depend only on pretreatment covariates, the graph, and the specified intervention.

\subsection{Proper target-aligned priors and the observed-row posterior}
Each representation has a learned Gaussian prior with mean $b$ and positive-definite covariance $\Sigma$. Let $C$ contain the population-average direct and treated-spillover query rows,
\[
 C=\begin{bmatrix}N^{-1}\sum_i\{\vect q_i(10)-\vect q_i(00)\}\\
 N^{-1}\sum_i\{\vect q_i(11)-\vect q_i(10)\}\end{bmatrix}.
\]
When $C\Sigma C^\top$ has rank two, use the covariance
\begin{equation}
 \Sigma_\gamma=\Sigma+\gamma\Sigma C^\top(C\Sigma C^\top)^{-1}C\Sigma.
 \label{eq:j-target-prior}
\end{equation}
A single learned $\gamma\in[0,64]$ applies across contexts. Finite inflation preserves a proper Gaussian prior and its normalized marginal likelihood. We check the rank condition before observing outcomes.

For component $k$, let $F_{O,k}$ collect the observed factual rows and $\vect q_i^{(k)}(a)$ denote the corresponding query row in \eqref{eq:j-query}. With prior weight $\omega_k$ and noise variance $\sigma_k^2>0$, Gaussian conditioning gives
\begin{align}
 V_k&=F_{O,k}\Sigma_{\gamma,k}F_{O,k}^\top+\sigma_k^2I_m,\nonumber\\
 b_k^+&=b_k+\Sigma_{\gamma,k}F_{O,k}^\top V_k^{-1}(Y_O-F_{O,k}b_k),\label{eq:j-posterior}\\
 w_k^+&\propto\omega_k\varphi_m(Y_O;F_{O,k}b_k,V_k),\quad \sum_kw_k^+=1.\nonumber
\end{align}
Here $\varphi_m$ is the $m$-dimensional Gaussian density. The mixture pairs each representation with four noise variances, $(0.25,1,4,16)$ times a learned bounded scale. Cholesky solves operate in observation or coefficient space according to dimension. The posterior mean for arm $a$ at each of the $N$ nodes is
\begin{equation}
 \widehat\mu_i(a)=\sum_k w_k^+\vect q_i^{(k)}(a)b_k^+.
 \label{eq:j-arm-mean}
\end{equation}
The common means define the contrasts in equations~\eqref{eq:direct-ite}--\eqref{eq:total-ite}, and hence enforce total = direct + treated spillover exactly. These are posterior means under a learned working prior. The reported metric intervals quantify simulation uncertainty. They do not provide posterior or design-based intervals for the effects.

\subsection{Offline fitting and one global predictor}
We train on 1,972 mechanisms with eight assignment and noise draws each. The supervised objective combines raw arm MSE, ITE MSE, ATE MSE, and conditional prediction-variance penalties,
\begin{equation}
\begin{aligned}
 \mathcal L={}&0.1\mathcal L_{\rm arm}+0.3\mathcal L_{\rm ITE}\\
 &+0.7\mathcal L_{\rm ATE}+0.025\mathcal L_{\rm var}.
\end{aligned}
 \label{eq:training-loss}
\end{equation}
We train with AdamW for 60 epochs. Training and validation use all factual outcomes, with exact simulated arm means as targets.

A separate validation set of 474 mechanisms selects epoch 31 using the six ITE and ATE contrasts. This choice holds across families, budgets, and effects. Appendix~\ref{app:prediction-training} gives the training and selection protocol.

\subsection{Small-network calibration with coherent arm aggregation}
\label{sec:regional-calibration}
For $N<50$ and $m=N$, we combine the core predictor with two auxiliary-trained kernel--linear mixtures, the kernel prior $K_1$ and the calibrated kernel $K_2$. Otherwise we use Algorithm~\ref{alg:ni_pfn} unchanged. A separate regional development study fixes the calibration parameters and weights (Appendix~\ref{app:regional}). The small-network arm predictor is
\begin{equation}
 \begin{aligned}
 \widehat\mu_i(a)={}&0.25\widehat\mu_i^{\mathrm{core}*}(a)+0.375\widehat\mu_i^{K_1^*}(a)\\
                   &+0.375\widehat\mu_i^{K_2^*}(a),
 \end{aligned}
 \label{eq:regional-arm-ensemble}
\end{equation}
where stars denote calibrated predictions. The same weights apply to both cities and all four arms, preserving the direct--spillover--total identity. The encoder weights remain frozen, and current outcomes enter only the component posterior updates.
\section{Statistical guarantees and their deployment conditions}
\label{sec:theory}
Individual predictions and a common prediction equal to their mean have the same network average. Proposition~\ref{prop:individual-gain} shows that individual predictions reduce conditional mean squared error when the predictable variation across nodes exceeds the error in estimating that variation. Under the fitted prior, conditioning on additional outcomes cannot increase the expected squared error (Appendix~\ref{app:ite-risk}). Lower average risk under this prior does not guarantee improvement for each fixed mechanism (Proposition~\ref{prop:shrinkage}).

\begin{table*}[t]
\centering
\caption{\textbf{Individual and average effect accuracy with 250 of 500 outcomes observed.} Each of the seven reference families contributes 12 mechanisms. We average absolute conditional bias and sample variance over mechanisms, computing both per node first for individual effects. RMSE gives equal weight to each family across 1,000 assignments. Shading ranks fully supported estimates within each panel and column. Bold marks the minimum.}
\label{tab:compact-named-effects}
\begingroup
\footnotesize
\setlength{\tabcolsep}{3pt}
\renewcommand{\arraystretch}{1.08}
\begin{tabular*}{\linewidth}{@{\extracolsep{\fill}}l*{9}{r}@{}}
\toprule
 & \multicolumn{3}{c}{Direct} & \multicolumn{3}{c}{Treated spillover} & \multicolumn{3}{c}{Total} \\
\cmidrule(lr){2-4}\cmidrule(lr){5-7}\cmidrule(lr){8-10}
Method & $|\mathrm{Bias}|$ & Variance & RMSE & $|\mathrm{Bias}|$ & Variance & RMSE & $|\mathrm{Bias}|$ & Variance & RMSE \\
\midrule
\multicolumn{10}{l}{\textbf{A. Individual effects (ITE)}}\\\addlinespace[2pt]
\ipfn & \cellcolor{blue!24}\textbf{0.1451} & \cellcolor{blue!24}\textbf{0.0343} & \cellcolor{blue!17}0.2746 & \cellcolor{blue!11}0.1191 & \cellcolor{blue!17}0.0141 & \cellcolor{blue!24}\textbf{0.1902} & \cellcolor{blue!24}\textbf{0.1890} & \cellcolor{blue!24}\textbf{0.0542} & \cellcolor{blue!24}\textbf{0.3490} \\
Kernel prior & \cellcolor{blue!11}0.1504 & \cellcolor{blue!11}0.0365 & \cellcolor{blue!11}0.2786 & \cellcolor{blue!17}0.1182 & \cellcolor{blue!11}0.0201 & \cellcolor{blue!11}0.2047 & \cellcolor{blue!11}0.2021 & \cellcolor{blue!17}0.0637 & \cellcolor{blue!11}0.3674 \\
Calibrated kernel & \cellcolor{blue!17}0.1483 & \cellcolor{blue!17}0.0354 & \cellcolor{blue!24}\textbf{0.2730} & \cellcolor{blue!24}\textbf{0.1125} & \cellcolor{blue!7}0.0207 & \cellcolor{blue!17}0.2009 & \cellcolor{blue!17}0.1917 & \cellcolor{blue!11}0.0644 & \cellcolor{blue!17}0.3584 \\
HINet & \cellcolor{blue!7}0.2332 & \cellcolor{blue!7}0.1955 & \cellcolor{blue!7}0.5257 & \cellcolor{blue!4}0.1747 & \cellcolor{blue!2}0.1754 & \cellcolor{blue!4}0.4609 & \cellcolor{blue!7}0.3215 & \cellcolor{blue!7}0.4260 & \cellcolor{blue!7}0.7560 \\
HyperSCI$^*$ & \cellcolor{blue!4}0.2945 & \cellcolor{blue!4}1.4721 & \cellcolor{blue!4}1.2245 & \cellcolor{blue!2}0.3752 & \cellcolor{blue!24}$\mathbf{2.42\times 10^{-9}}$ & \cellcolor{blue!2}0.4681 & \cellcolor{blue!2}0.4674 & \cellcolor{blue!4}1.4721 & \cellcolor{blue!4}1.3030 \\
Stabilized TNet & \cellcolor{blue!2}0.2993 & \cellcolor{blue!2}1.5894 & \cellcolor{blue!2}1.2704 & \cellcolor{blue!7}0.1335 & \cellcolor{blue!4}0.0744 & \cellcolor{blue!7}0.3168 & \cellcolor{blue!4}0.3430 & \cellcolor{blue!2}1.6519 & \cellcolor{blue!2}1.3112 \\
\midrule
\multicolumn{10}{l}{\textbf{B. Average effects (ATE)}}\\\addlinespace[2pt]
\ipfn & \cellcolor{blue!1}0.0742 & \cellcolor{blue!16}0.0182 & \cellcolor{blue!16}0.1603 & \cellcolor{blue!6}0.0757 & \cellcolor{blue!20}0.0100 & \cellcolor{blue!24}\textbf{0.1330} & \cellcolor{blue!9}0.0808 & \cellcolor{blue!20}0.0307 & \cellcolor{blue!24}\textbf{0.1978} \\
F-z2 & \cellcolor{blue!20}0.0506 & \cellcolor{blue!5}0.0417 & \cellcolor{blue!5}0.2055 & \cellcolor{blue!24}\textbf{0.0422} & \cellcolor{blue!9}0.0569 & \cellcolor{blue!12}0.2349 & \cellcolor{blue!20}0.0617 & \cellcolor{blue!9}0.0573 & \cellcolor{blue!12}0.2433 \\
Lin-z2 & \cellcolor{blue!24}\textbf{0.0480} & \cellcolor{blue!7}0.0417 & \cellcolor{blue!10}0.2040 & \cellcolor{blue!15}0.0432 & \cellcolor{blue!6}0.0585 & \cellcolor{blue!9}0.2385 & \cellcolor{blue!24}\textbf{0.0580} & \cellcolor{blue!6}0.0590 & \cellcolor{blue!9}0.2453 \\
HT & \cellcolor{blue!5}0.0635 & \cellcolor{blue!1}0.0679 & \cellcolor{blue!1}0.2619 & \cellcolor{blue!2}0.0974 & \cellcolor{blue!1}0.2161 & \cellcolor{blue!1}0.4649 & \cellcolor{blue!2}0.1082 & \cellcolor{blue!1}0.2079 & \cellcolor{blue!1}0.4595 \\
H\'ajek & \cellcolor{blue!16}0.0519 & \cellcolor{blue!3}0.0455 & \cellcolor{blue!3}0.2141 & \cellcolor{blue!20}0.0423 & \cellcolor{blue!4}0.0652 & \cellcolor{blue!6}0.2509 & \cellcolor{blue!15}0.0645 & \cellcolor{blue!4}0.0639 & \cellcolor{blue!6}0.2560 \\
AIPW & \cellcolor{blue!10}0.0620 & \cellcolor{blue!1}0.0617 & \cellcolor{blue!1}0.2503 & \cellcolor{blue!4}0.0802 & \cellcolor{blue!2}0.1493 & \cellcolor{blue!4}0.3851 & \cellcolor{blue!4}0.0919 & \cellcolor{blue!2}0.1503 & \cellcolor{blue!4}0.3894 \\
CausalPFN ($S=0$) & \cellcolor{blue!13}0.0589 & \cellcolor{blue!10}0.0403 & \cellcolor{blue!7}0.2055 & \multicolumn{1}{c}{--} & \multicolumn{1}{c}{--} & \multicolumn{1}{c}{--} & \multicolumn{1}{c}{--} & \multicolumn{1}{c}{--} & \multicolumn{1}{c}{--} \\
Non-interference OLS & \cellcolor{blue!7}0.0634 & \cellcolor{blue!13}0.0282 & \cellcolor{blue!13}0.1806 & \cellcolor{blue!1}0.3521 & \cellcolor{red!24}\textbf{0.0000} & \cellcolor{blue!2}0.4303 & \cellcolor{blue!1}0.3420 & \cellcolor{blue!24}\textbf{0.0282} & \cellcolor{blue!2}0.4449 \\
Kernel prior & \cellcolor{blue!1}0.0739 & \cellcolor{blue!24}\textbf{0.0177} & \cellcolor{blue!20}0.1582 & \cellcolor{blue!9}0.0637 & \cellcolor{blue!15}0.0149 & \cellcolor{blue!15}0.1414 & \cellcolor{blue!6}0.0845 & \cellcolor{blue!15}0.0325 & \cellcolor{blue!15}0.2027 \\
Calibrated kernel & \cellcolor{blue!3}0.0692 & \cellcolor{blue!20}0.0178 & \cellcolor{blue!24}\textbf{0.1556} & \cellcolor{blue!12}0.0600 & \cellcolor{blue!12}0.0151 & \cellcolor{blue!20}0.1387 & \cellcolor{blue!12}0.0731 & \cellcolor{blue!12}0.0332 & \cellcolor{blue!20}0.1993 \\
\bottomrule
\end{tabular*}
\endgroup
\vspace{3pt}
\begin{minipage}{\linewidth}\scriptsize
$^*$HyperSCI uses each edge as a two-node hyperedge. Non-interference OLS fixes spillover at zero.
F-z2 and Lin-z2 use the same two-dimensional covariate projection. HT denotes Horvitz--Thompson. AIPW uses an independent ridge pilot.
CausalPFN estimates only the direct contrast at low exposure.
\end{minipage}
\end{table*}

For average effects, an independent pilot can supply predictions $g_i(a)$ before deployment. With all outcomes observed and known assignment probabilities, the corrected arm score
\[
 U_i(a)=g_i(a)+\frac{I_i(a)}{\pi_i(a)}\{Y_i^{\rm obs}-g_i(a)\}
\]
has expectation $\mu_i(a)$. Theorems~\ref{thm:finite} and~\ref{thm:clt} give a finite-sample risk bound and a normal approximation for the resulting average contrast under explicit network sparsity conditions. These guarantees concern a separate experiment. The predictions in Algorithm~\ref{alg:ni_pfn} depend on the current factual outcomes. Appendix~\ref{app:statements} and Figure~\ref{fig:theory_flow} detail these conditions.
\section{Experiments}
\label{sec:experiments}

We evaluate one frozen \ipfn across 31 configurations of 500-node networks at $m=50,125,250$ observed outcomes. Seven of the 23 general network configurations form the reference set for the main baseline comparison. We also compare six methods on five group sizes and three bipartitions at $m=50$.

\subsection{Individual and average effect estimation}
\label{sec:exp-setup}

\textbf{Experimental design.}
The seven reference families vary graph structure, degree, noise and the relation between covariates and outcomes (Appendix~\ref{app:phase6-sparse-dgp}). Each node has 20 covariates. Let $h_j$ be a latent feature vector and $J_i(\vect T)=d_i^{-1}\sum_j A_{ij}T_jh_j$. The noise-free response is
\begin{equation}
\begin{aligned}
 y_i(\vect T)&=b_i+T_i\tau_i^{\rm sim}+(\gamma_i+T_i\eta_i)E_i(\vect T)\\
             &\quad+(\rho+T_i\zeta)^\top J_i(\vect T).
\end{aligned}
\label{eq:sparse-main-dgp}
\end{equation}
Here $\tau_i^{\rm sim}$ is the coefficient of own treatment at zero exposure. The last term allows two assignments with the same treated fraction to have different outcomes. The estimators observe neither the latent features nor the response coefficients.
The seven families contribute 12 mechanisms each and 1,000 assignments in total. A random node ordering, fixed within each mechanism, defines nested observation sets of size 50, 125 and 250. Within each comparison, all methods use the same factual inputs. We average squared errors within families, weight families equally and take the square root.

\textbf{Individual effects.}
Panel A of Table~\ref{tab:compact-named-effects} compares six methods at $m=250$. The two kernel mixtures use auxiliary training data. We fit HINet \citep{caljon2026hinet}, the pair-edge adaptation of HyperSCI \citep{ma2022learning} and stabilized TNet \citep{chen2024doubly} on each input.

For direct, treated spillover and total effects, the pooled \ipfn RMSEs are 0.2746, 0.1902 and 0.3490. The calibrated kernel has slightly lower direct-effect RMSE (0.2730). \ipfn outperforms both kernels on spillover and total effects and all three neural methods on every contrast.

Against the eligible external ITE baselines in Appendix~\ref{app:baseline-catalog}, \ipfn ranks first on all three pooled contrasts at both $m=50$ and $m=125$. Across the seven families, three budgets and three contrasts, it ranks first in 45 of 63 comparisons (Table~\ref{tab:matched-controls}). At $m=50$, scoring only unobserved nodes changes each pooled \ipfn ITE RMSE by less than 0.001.

\textbf{Average effects.}
In panel B, the pooled \ipfn RMSEs of 0.1603, 0.1330 and 0.1978 are 22.0\%, 43.4\% and 18.7\% lower than for F-z2. Direct-effect variance falls from 0.0417 to 0.0182, while absolute bias rises from 0.0506 to 0.0742. Direct-effect RMSE is 0.2619 for HT, 0.2141 for H\'ajek and 0.2503 for AIPW. The calibrated kernel attains the minimum (0.1556).

\begin{table*}[!t]\centering\footnotesize\setlength{\tabcolsep}{3.5pt}
\renewcommand{\arraystretch}{1.08}
\caption{\textbf{Regional semi-synthetic RMSE.} We use 64 mechanisms and 32 assignments per mechanism with all outcomes observed. The regional \ipfn ensemble combines the calibrated predictor and two calibrated kernels ($K_1,K_2$). Brackets give pointwise 95\% bootstrap intervals. Blue shading ranks methods with full support within each column and panel. Bold marks the minimum. $^\dagger$Partial estimates show their support counts and are unranked.}\label{tab:regional-full}
\begin{tabular}{lcccccc}\toprule
&\multicolumn{3}{c}{AA: 10 regions, rook graph}&\multicolumn{3}{c}{AB: 17 regions, symmetric 2NN}\\
\cmidrule(lr){2-4}\cmidrule(lr){5-7}
Method&Direct&Spillover&Total&Direct&Spillover&Total\\\midrule
\multicolumn{7}{l}{\textbf{A. Individual effects}}\\\addlinespace[2pt]
\ipfn & \cellcolor{blue!24}\makecell{\textbf{0.583}\\{\scriptsize [0.530,0.635]}} & \cellcolor{blue!20}\makecell{0.520\\{\scriptsize [0.472,0.571]}} & \cellcolor{blue!19}\makecell{0.846\\{\scriptsize [0.766,0.923]}} & \cellcolor{blue!24}\makecell{\textbf{0.500}\\{\scriptsize [0.462,0.538]}} & \cellcolor{blue!24}\makecell{\textbf{0.427}\\{\scriptsize [0.386,0.468]}} & \cellcolor{blue!24}\makecell{\textbf{0.729}\\{\scriptsize [0.676,0.782]}} \\
$K_1$ (regional) & \cellcolor{blue!9}\makecell{0.595\\{\scriptsize [0.545,0.644]}} & \cellcolor{blue!12}\makecell{0.562\\{\scriptsize [0.503,0.622]}} & \cellcolor{blue!9}\makecell{0.888\\{\scriptsize [0.805,0.969]}} & \cellcolor{blue!9}\makecell{0.519\\{\scriptsize [0.479,0.559]}} & \cellcolor{blue!12}\makecell{0.453\\{\scriptsize [0.405,0.498]}} & \cellcolor{blue!9}\makecell{0.770\\{\scriptsize [0.707,0.833]}} \\
$K_2$ (regional) & \cellcolor{blue!19}\makecell{0.585\\{\scriptsize [0.532,0.638]}} & \cellcolor{blue!24}\makecell{\textbf{0.515}\\{\scriptsize [0.472,0.561]}} & \cellcolor{blue!24}\makecell{\textbf{0.840}\\{\scriptsize [0.764,0.914]}} & \cellcolor{blue!19}\makecell{0.500\\{\scriptsize [0.463,0.538]}} & \cellcolor{blue!16}\makecell{0.439\\{\scriptsize [0.399,0.479]}} & \cellcolor{blue!19}\makecell{0.730\\{\scriptsize [0.683,0.779]}} \\
Kernel ensemble & \cellcolor{blue!14}\makecell{0.588\\{\scriptsize [0.538,0.638]}} & \cellcolor{blue!16}\makecell{0.539\\{\scriptsize [0.486,0.595]}} & \cellcolor{blue!14}\makecell{0.865\\{\scriptsize [0.785,0.944]}} & \cellcolor{blue!14}\makecell{0.510\\{\scriptsize [0.470,0.548]}} & \cellcolor{blue!20}\makecell{0.438\\{\scriptsize [0.393,0.481]}} & \cellcolor{blue!14}\makecell{0.750\\{\scriptsize [0.693,0.808]}} \\
Exposure ridge & \cellcolor{blue!4}\makecell{0.772\\{\scriptsize [0.715,0.829]}} & \cellcolor{blue!8}\makecell{0.660\\{\scriptsize [0.601,0.721]}} & \cellcolor{blue!4}\makecell{1.193\\{\scriptsize [1.080,1.303]}} & \cellcolor{blue!4}\makecell{0.685\\{\scriptsize [0.636,0.738]}} & \cellcolor{blue!8}\makecell{0.501\\{\scriptsize [0.463,0.541]}} & \cellcolor{blue!4}\makecell{0.981\\{\scriptsize [0.896,1.069]}} \\
CausalPFN ($S=0$) & \makecell{1.431$^\dagger$\\{\scriptsize 2043/2048}} & \textemdash & \textemdash & \makecell{1.305$^\dagger$\\{\scriptsize 2047/2048}} & \textemdash & \textemdash \\
Non-interference OLS & \makecell{1.070$^\dagger$\\{\scriptsize 2043/2048}} & \cellcolor{blue!4}\makecell{0.749\\{\scriptsize [0.659,0.841]}} & \makecell{1.372$^\dagger$\\{\scriptsize 2043/2048}} & \makecell{0.761$^\dagger$\\{\scriptsize 2047/2048}} & \cellcolor{blue!4}\makecell{0.612\\{\scriptsize [0.540,0.682]}} & \makecell{1.047$^\dagger$\\{\scriptsize 2047/2048}} \\
\midrule
\multicolumn{7}{l}{\textbf{B. Average effects}}\\\addlinespace[2pt]
\ipfn & \cellcolor{blue!20}\makecell{0.395\\{\scriptsize [0.348,0.440]}} & \cellcolor{blue!21}\makecell{0.344\\{\scriptsize [0.298,0.392]}} & \cellcolor{blue!20}\makecell{0.596\\{\scriptsize [0.525,0.664]}} & \cellcolor{blue!24}\makecell{\textbf{0.357}\\{\scriptsize [0.310,0.403]}} & \cellcolor{blue!24}\makecell{\textbf{0.314}\\{\scriptsize [0.271,0.354]}} & \cellcolor{blue!20}\makecell{0.542\\{\scriptsize [0.478,0.607]}} \\
$K_1$ (regional) & \cellcolor{blue!12}\makecell{0.409\\{\scriptsize [0.360,0.457]}} & \cellcolor{blue!14}\makecell{0.401\\{\scriptsize [0.340,0.462]}} & \cellcolor{blue!12}\makecell{0.649\\{\scriptsize [0.565,0.730]}} & \cellcolor{blue!12}\makecell{0.374\\{\scriptsize [0.322,0.423]}} & \cellcolor{blue!14}\makecell{0.344\\{\scriptsize [0.289,0.394]}} & \cellcolor{blue!12}\makecell{0.582\\{\scriptsize [0.503,0.657]}} \\
$K_2$ (regional) & \cellcolor{blue!24}\makecell{\textbf{0.393}\\{\scriptsize [0.349,0.437]}} & \cellcolor{blue!24}\makecell{\textbf{0.332}\\{\scriptsize [0.296,0.369]}} & \cellcolor{blue!24}\makecell{\textbf{0.579}\\{\scriptsize [0.516,0.641]}} & \cellcolor{blue!20}\makecell{0.358\\{\scriptsize [0.312,0.405]}} & \cellcolor{blue!21}\makecell{0.326\\{\scriptsize [0.288,0.361]}} & \cellcolor{blue!24}\makecell{\textbf{0.542}\\{\scriptsize [0.486,0.598]}} \\
Kernel ensemble & \cellcolor{blue!16}\makecell{0.402\\{\scriptsize [0.354,0.448]}} & \cellcolor{blue!17}\makecell{0.372\\{\scriptsize [0.317,0.427]}} & \cellcolor{blue!16}\makecell{0.621\\{\scriptsize [0.544,0.696]}} & \cellcolor{blue!16}\makecell{0.366\\{\scriptsize [0.315,0.414]}} & \cellcolor{blue!17}\makecell{0.326\\{\scriptsize [0.277,0.372]}} & \cellcolor{blue!16}\makecell{0.563\\{\scriptsize [0.490,0.633]}} \\
Exposure ridge & \cellcolor{blue!8}\makecell{0.610\\{\scriptsize [0.542,0.676]}} & \cellcolor{blue!11}\makecell{0.499\\{\scriptsize [0.433,0.566]}} & \cellcolor{blue!8}\makecell{1.012\\{\scriptsize [0.890,1.129]}} & \cellcolor{blue!8}\makecell{0.527\\{\scriptsize [0.464,0.594]}} & \cellcolor{blue!11}\makecell{0.379\\{\scriptsize [0.333,0.426]}} & \cellcolor{blue!8}\makecell{0.801\\{\scriptsize [0.703,0.899]}} \\
F-z2 & \makecell{1.280$^\dagger$\\{\scriptsize 1752/2048}} & \makecell{1.498$^\dagger$\\{\scriptsize 1388/2048}} & \makecell{1.684$^\dagger$\\{\scriptsize 1150/2048}} & \makecell{0.803$^\dagger$\\{\scriptsize 1988/2048}} & \makecell{1.005$^\dagger$\\{\scriptsize 1469/2048}} & \makecell{1.039$^\dagger$\\{\scriptsize 1412/2048}} \\
Lin-z2 & \makecell{4.000$^\dagger$\\{\scriptsize 876/2048}} & \makecell{4.273$^\dagger$\\{\scriptsize 280/2048}} & \makecell{3.692$^\dagger$\\{\scriptsize 166/2048}} & \makecell{8.759$^\dagger$\\{\scriptsize 1747/2048}} & \makecell{13.541$^\dagger$\\{\scriptsize 1051/2048}} & \makecell{11.633$^\dagger$\\{\scriptsize 902/2048}} \\
HT & \cellcolor{blue!4}\makecell{1.140\\{\scriptsize [1.069,1.215]}} & \cellcolor{blue!4}\makecell{2.468\\{\scriptsize [2.170,2.768]}} & \cellcolor{blue!4}\makecell{2.464\\{\scriptsize [2.167,2.761]}} & \cellcolor{blue!4}\makecell{0.885\\{\scriptsize [0.830,0.940]}} & \cellcolor{blue!4}\makecell{2.247\\{\scriptsize [1.978,2.522]}} & \cellcolor{blue!4}\makecell{2.132\\{\scriptsize [1.885,2.383]}} \\
H\'ajek & \makecell{1.101$^\dagger$\\{\scriptsize 1752/2048}} & \makecell{1.406$^\dagger$\\{\scriptsize 1388/2048}} & \makecell{1.374$^\dagger$\\{\scriptsize 1150/2048}} & \makecell{0.793$^\dagger$\\{\scriptsize 1988/2048}} & \makecell{1.072$^\dagger$\\{\scriptsize 1469/2048}} & \makecell{1.070$^\dagger$\\{\scriptsize 1412/2048}} \\
CausalPFN ($S=0$) & \makecell{0.941$^\dagger$\\{\scriptsize 2043/2048}} & \textemdash & \textemdash & \makecell{0.704$^\dagger$\\{\scriptsize 2047/2048}} & \textemdash & \textemdash \\
Non-interference OLS & \makecell{0.937$^\dagger$\\{\scriptsize 2043/2048}} & \cellcolor{blue!7}\makecell{0.593\\{\scriptsize [0.502,0.685]}} & \makecell{1.147$^\dagger$\\{\scriptsize 2043/2048}} & \makecell{0.613$^\dagger$\\{\scriptsize 2047/2048}} & \cellcolor{blue!7}\makecell{0.517\\{\scriptsize [0.434,0.596]}} & \makecell{0.837$^\dagger$\\{\scriptsize 2047/2048}} \\
\bottomrule\end{tabular}
\end{table*}

\textbf{Computation.}
Figures~\ref{fig:sparse-matched-accuracy} and~\ref{fig:sparse-matched-runtime} compare accuracy on 84 matched inputs and single-thread running time on three fixed inputs. Median online time is 13.21--22.68\,ms for \ipfn, 28.60--34.78\,s for HINet, 19.43--26.06\,s for HyperSCI and 69.79--78.49\,s for stabilized TNet. Timing includes fitting or conditioning and prediction, excluding pretraining and model loading.

\subsection{Interference across network structures}
\label{sec:exp-extensions}

Table~\ref{tab:graph-extensions-summary} reports \ipfn errors across all 31 configurations. As the number of observed outcomes increases from 50 to 250, individual total-effect RMSE falls from 0.4769 to 0.3293 on general networks, from 0.3858 to 0.2340 under partial interference and from 0.4731 to 0.2861 on bipartite networks.

\textbf{Does predicting differences between nodes help?}
Assigning the estimated network average to every node preserves the average effect. Appendix~\ref{app:ite-risk} characterizes the change in prediction risk. With 50 outcomes observed, individual predictions reduce total-effect RMSE on the 450 remaining nodes by 13.9\% on general networks, 15.3\% under partial interference and 15.9\% on bipartite networks (Appendix~\ref{app:paired-transfer}).

\textbf{Partial interference and bipartite networks.}
Under partial interference, nodes interact only within fully connected groups. In bipartite networks, edges connect only nodes on opposite sides. We randomize treatment on both sides and supply the graph without group or side labels. With 50 outcomes observed, \ipfn has the lowest pooled RMSE among six methods for all three individual effects in each setting (Table~\ref{tab:ite-transfer}). The ranking holds for the 450 unobserved nodes and for network averages (Appendix~\ref{app:paired-transfer}). The calibrated kernel has lower spillover RMSE with 50 or 100 nodes per group.

\textbf{Held-out configurations.}
Pretraining and validation include both network structures but exclude groups of 100 nodes and bipartitions with one quarter of the nodes on one side. With 50 outcomes observed, individual total-effect RMSE is 0.3434 for five groups of 100 nodes and 0.4683 for the split into 125 and 375 nodes (Table~\ref{tab:graph-extensions-summary}).

\textbf{Variation across response mechanisms.}
In the unshared nonlinear family (Table~\ref{tab:phase6-sparse-family-grid}), the simulator draws a fresh projection for each mechanism. At all three budgets, \ipfn has lower individual spillover RMSE than both kernels, while the kernel prior has lower individual total-effect RMSE. For direct effects, \ipfn outperforms both kernels only at $m=50$.

\subsection{Semi-synthetic experiments with real regional data}
\label{sec:city-current}
The regional study evaluates the fixed small-network rule in Section~\ref{sec:regional-calibration} on covariates from two marketplace datasets. It combines the calibrated core and kernel arm predictions with the fixed weights in \eqref{eq:regional-arm-ensemble}. We simulate treatments and outcomes on graphs of ten and seventeen regions, with all outcomes observed. The historical campaign effects remain unknown. Appendix~\ref{app:regional} gives the input transformation, graph construction, and calibration protocol.

Table~\ref{tab:regional-full} reports individual and average effects under the nonlinear response. Relative to exposure ridge, regional \ipfn reduces all twelve RMSEs by 14.8--41.1\%. Against the strongest comparator with full support in each column, it has lower RMSE in four of six individual and two of six average effect comparisons. The largest relative losses are 0.98\% and 3.75\%, respectively. Table~\ref{tab:regional-bias} gives the bias and variance decomposition for average effects. Appendix~\ref{app:social} reports results for two further empirical networks.
\section{Discussion}\label{sec:discussion}
We introduced \ipfn, a prior-fitted network for estimating individual and average causal effects under network interference. By combining pretraining across tasks with Bayesian inference, \ipfn jointly estimates direct, spillover, and total effects for all individuals in a single posterior update and computes their network averages. The pretrained model requires no retraining or hyperparameter tuning on new tasks, reducing the need for task-specific modeling and optimization. Across diverse network structures and interference mechanisms, \ipfn achieved high estimation accuracy and generalized well. In our timing experiments, \ipfn estimated causal effects for the entire network in milliseconds.

\newpage
\appendix
\onecolumn

\section{Finite design identities and configuration-dependent interference}
\label{app:finite-design-identities}

This appendix separates the assignment identities from statistical claims about
an estimated predictor. The identities hold for arbitrary fixed local response
functions. They therefore permit interference through the identities and
covariates of treated neighbors. Exact unbiasedness of an augmented estimator
additionally requires its fitted surrogate to be fixed under the deployment
assignment law used in the expectation.

\subsection{Configuration averaging and the stochastic target}
\label{app:configuration-averaging}

Fix the graph and covariates. Write $\mathcal V_i=\{0,1\}^{d_i}$ for
the neighbor-assignment space and let $y_i(t,v)$ be the noise-free response
when unit $i$ receives $t$ and its ordered neighbor configuration is $v$.
For $s\in\{0,1\}$, let
\[
 \mathcal V_i^s
 =\left\{v\in\mathcal V_i:
   \mathbf 1\left\{\lvert v\rvert>\lfloor d_i/2\rfloor\right\}=s\right\}.
\]
Under independent Bernoulli assignment with $0<p_T<1$, define
\[
 P_i^s=\sum_{v\in\mathcal V_i^s}p_T^{\lvert v\rvert}(1-p_T)^{d_i-\lvert v\rvert},
 \qquad
 \rho_i^s(v)=\frac{p_T^{\lvert v\rvert}(1-p_T)^{d_i-\lvert v\rvert}}{P_i^s},
 \qquad
 \mu_i(t,s)=\sum_{v\in\mathcal V_i^s}\rho_i^s(v)y_i(t,v).
\]
Both $P_i^s$ are strictly positive when $d_i\ge1$. Let
\[
 m_i^0(t,k/d_i)
 =\binom{d_i}{k}^{-1}\sum_{v:\lvert v\rvert=k}y_i(t,v).
\]
This is a design average over configurations, rather than an assertion that
the treated-neighbor proportion is a sufficient outcome exposure.

\begin{proposition}[Exact refinement by treated-neighbor count]
\label{prop:configuration-count-refinement}
For every $t,s$,
\[
 \mu_i(t,s)=\sum_{k\in\mathcal K_i^s}
 \frac{\binom{d_i}{k}p_T^k(1-p_T)^{d_i-k}}{P_i^s}
 m_i^0(t,k/d_i).
\]
The equality does not require $y_i(t,v)=y_i(t,v')$ when
$\lvert v\rvert=\lvert v'\rvert$.
\end{proposition}
\begin{proof}
The sets $\{v:\lvert v\rvert=k\}$, indexed by $k\in\mathcal K_i^s$,
partition $\mathcal V_i^s$. Every configuration in the $k$th set has
assignment mass $p_T^k(1-p_T)^{d_i-k}$, and there are
$\binom{d_i}{k}$ such configurations. Consequently,
\begin{align*}
 \mu_i(t,s)
 &=\frac{1}{P_i^s}\sum_{k\in\mathcal K_i^s}
   p_T^k(1-p_T)^{d_i-k}\sum_{v:\lvert v\rvert=k}y_i(t,v)\\
 &=\sum_{k\in\mathcal K_i^s}
   \frac{\binom{d_i}{k}p_T^k(1-p_T)^{d_i-k}}{P_i^s}
   m_i^0(t,k/d_i).
\end{align*}
Every sum is finite, so rearrangement introduces no integrability condition.
\end{proof}

The distinction is substantive even on a three-node star. Give its two
neighbors covariates zero and one, and let the root's response be the treatment
of the neighbor with covariate one. The configurations $(1,0)$ and $(0,1)$
both have exposure $1/2$, but their root responses differ. Hence no function
of the treated-neighbor proportion represents this response surface. Both
configurations nevertheless contribute to the well-defined stochastic arm
mean. This counterexample is verified in Lean as
\texttt{count\_exposure\_not\_sufficient}.

\subsection{Horvitz--Thompson and frozen-surrogate augmentation}
\label{app:finite-augmentation}

Let $a=(t,s)$, $I_i(a)=\mathbf 1\{(T_i,S_i)=a\}$, and
$\pi_i(a)=\Pr\{I_i(a)=1\mid A,X\}>0$. Consistency and the
design-averaged definition imply
\begin{equation}
 \mathbb E\{I_i(a)Y_i^{\rm obs}\mid A,X\}
 =\pi_i(a)\mu_i(a).
 \label{eq:finite-arm-moment}
\end{equation}
Here a mean-zero observation error may be included provided its conditional
mean is zero given the full assignment, graph, and covariates. In particular,
the identity retains all configuration dependence in $y_i$.

\begin{proposition}[Finite design unbiasedness]
\label{prop:finite-ht-unbiased}
For $\widehat\mu^{\rm HT}(a)=N^{-1}\sum_i I_i(a)Y_i^{\rm obs}/\pi_i(a)$,
\[
 \mathbb E\{\widehat\mu^{\rm HT}(a)\mid A,X\}
 =\frac1N\sum_i\mu_i(a).
\]
The same equality holds for each difference of two arm means, without
independence between the summands indexed by $i$.
\end{proposition}
\begin{proof}
Divide \eqref{eq:finite-arm-moment} by the positive number $\pi_i(a)$,
sum over $i$, and use linearity of expectation. Subtract the corresponding
identity for the other arm. Dependence affects the variance, not this finite
expectation calculation.
\end{proof}

Now let $H$ denote an external pilot or other training information.
Require $H$ to be independent of deployment assignments and disturbances conditional on $(A,X)$. Conditional on $(H,A,X)$, suppose the deployment assignment retains the
stated design law and let $g_i(a)$ and $\bar\pi_i(a)>0$ be fixed.
Define
\[
 U_i(a)=g_i(a)+\frac{I_i(a)}{\bar\pi_i(a)}
          \{Y_i^{\rm obs}-g_i(a)\}.
\]
The response surrogate is indexed by the queried state and is constant
throughout that state when evaluating this residual.

\begin{proposition}[Exact product bias]
\label{prop:finite-dr-product}
Conditional on $(H,A,X)$,
\begin{equation}
 \mathbb E\{U_i(a)\mid H,A,X\}-\mu_i(a)
 =\frac{\bar\pi_i(a)-\pi_i(a)}{\bar\pi_i(a)}
   \{g_i(a)-\mu_i(a)\}.
 \label{eq:frozen-dr-product-bias}
\end{equation}
Consequently, the contribution is unbiased when either
$\bar\pi_i(a)=\pi_i(a)$ or $g_i(a)=\mu_i(a)$. Averaging preserves the
identity and both conclusions.
\end{proposition}
\begin{proof}
Because $g_i(a)$ is fixed under the conditional deployment law,
\[
 \mathbb E[I_i(a)\{Y_i^{\rm obs}-g_i(a)\}\mid H,A,X]
 =\pi_i(a)\{\mu_i(a)-g_i(a)\}.
\]
Therefore the left side of \eqref{eq:frozen-dr-product-bias} equals
\[
 g_i(a)-\mu_i(a)
 +\frac{\pi_i(a)}{\bar\pi_i(a)}\{\mu_i(a)-g_i(a)\}
 =\left(1-\frac{\pi_i(a)}{\bar\pi_i(a)}\right)
   \{g_i(a)-\mu_i(a)\},
\]
which is the asserted product. Either correct nuisance makes one factor
zero. Linearity proves the average identity.
\end{proof}

If instead the factual residual subtracts a fixed exact-exposure surface
$\bar m_i(T_i,E_i)$, set
$g_i(t,s)=\sum_k q_{ik}(s)\bar m_i(t,k/d_i)$. The same calculation
holds after averaging the surface within the state. A configuration-based
surface can be handled by averaging over $\rho_i^s(v)$. Thus the scalar
form above also describes the integrated bias of these fixed surfaces.

The conditioning requirement cannot be removed by treating a fitted
surrogate as if it were deterministic. For a simple counterexample, take
$Y\equiv0$, $I\sim\mathrm{Bernoulli}(1/2)$, and the same-sample fitted
surrogate $g=I$. Even with the correct propensity,
$U=g+2I(0-g)=-I$, so $\mathbb E U=-1/2$ although the target is zero.
An estimator fitted on deployment outcomes therefore needs a separate
sample, an appropriate network separation construction, or a proved
stability or replacement argument. This example explains the scope of
Proposition~\ref{prop:finite-dr-product} directly.

\subsection{Coherent contrasts and outcome-scale equivariance}
\label{app:contrast-scale-identities}

For any three real numbers $\mu_{00},\mu_{10},\mu_{11}$,
\begin{equation}
 \mu_{11}-\mu_{00}
 =(\mu_{10}-\mu_{00})+(\mu_{11}-\mu_{10}).
 \label{eq:coherent-total-identity}
\end{equation}
Cancellation proves the equality. It applies to exact means and fitted
means alike, provided all three effects are formed from one common set
of arm predictions. Computing each effect with a separate model does
not impose this coherence automatically.

For any fixed constants $a,b$, conditional arm averaging commutes with
the affine outcome transformation $y\mapsto ay+b$:
\[
 \mu_i^{\prime}(t,s)=a\mu_i(t,s)+b,
 \qquad
 \tau_i^{r\prime}=a\tau_i^r.
\]
Indeed, the conditional weights sum to one. Expanding the weighted sum
gives the first equality, and subtracting cancels $b$. The finite
assignment-law version is verified as \texttt{armMean\_affine}.

For an arbitrary prediction rule, this target identity alone does not
imply prediction equivariance. An explicit normalization wrapper does.
Suppose factual outcomes determine $c(y)$ and $s(y)>0$ satisfying, for
$a>0$,
\[
 c(ay+b)=ac(y)+b,\qquad s(ay+b)=as(y).
\]
Let $Q$ map the normalized factual context $(y-c)/s$ and all other
unchanged inputs to four normalized arm predictions. Reconstruct the
arm means as $\widehat\mu=c+sQ$. Then
\[
 \frac{ay+b-(ac+b)}{as}=\frac{y-c}{s},
 \qquad
 \widehat\mu(ay+b)=ac+b+asQ=a\widehat\mu(y)+b.
\]
The first identity makes the input to $Q$ identical. The second proves
the output claim. Subtraction gives
$\widehat\tau^{r}(ay+b)=a\widehat\tau^{r}(y)$, so an RMSE on the
original outcome scale changes by $a$. The wrapper may use only factual
outcomes to determine $c,s$. A positive lower bound imposed on $s$ must
scale with the outcome units if exact equivariance is claimed.

\subsection{Scope of machine verification}
\label{app:finite-lean-scope}

We formalized selected identities from Sections~\ref{app:configuration-averaging}--\ref{app:contrast-scale-identities}
using Lean~4.19.0 and mathlib~4.19.0. The formalization allows any finite
assignment law with nonnegative masses summing to one. The verified
statements include finite expectation linearity, stochastic target
refinement by a finite count partition, the HT arm and population-average
identities, the frozen-surrogate product bias and its two unbiased
branches, coherent effect decomposition, affine target averaging,
normalization arithmetic, and an explicit failure of count-exposure
sufficiency. The Lean conditional mean uses totalized real division, so
its interpretation as a conditional response requires positive event
mass. The product-bias statements explicitly assume nonzero denominators.

This formalization does not prove the manuscript's asymptotic normality,
network variance bounds, minimax statements, neural-network approximation
properties, fitted-nuisance regularity conditions, or equivalence between
the Python implementation and the mathematical definitions. Those claims
must be evaluated through their separate mathematical proofs and
implementation checks. No whole-manuscript verification claim follows
from the finite algebraic certificate.

\subsection{Interference and joint arm probabilities}
\label{app:propensity}
The intervention mean in \eqref{eq:design-integrated-outcome} averages over the exact exposure values
within level $s$ using the weights $q_{ik}(s)$.
Outcomes may therefore vary with the exact treated-neighbor
proportion, even within the same exposure level.

Graph-range sensitivity can diagnose sensitivity to the chosen neighborhood, although one factual graph cannot establish that no longer-range interference exists. The finite expectation identities extend to any correctly specified stochastic intervention, while the dependency-graph bounds require the stated locality and primitive independence.

For the design-based estimators, let $Z_i=(T_i,S_i)$ and
$I_i(a)=\ind(Z_i=a)$ for $a\in\{00,10,01,11\}$. Independence between own
treatment and neighbor assignments gives the known exposure propensity
\begin{equation}
  \pi_i(t,s)=p_T^t(1-p_T)^{1-t}
  \sum_{k\in\cK_i^s}\binom{d_i}{k}p_T^k(1-p_T)^{d_i-k}.
  \label{eq:joint-arm-probability}
\end{equation}

Positivity guarantees a well-defined intervention and inverse-probability correction. Under the stated Bernoulli design its probabilities are computable from degree, so it is directly diagnosable. Very small probabilities increase variance even when they remain positive. Trimming changes the target and must be reported as a different analysis. Observational assignments require their own joint assignment law. Substituting the randomized formula is not justified by an empirical treatment frequency.

\clearpage
\section{Statistical results and proofs}
\label{app:statements}
The stochastic target resolves which intervention is being estimated. A separate question is whether a learned prediction has the correct randomization expectation. We first show why prior averaging alone need not provide that property. We then give an exact correction identity, a finite-sample error bound, and a normal approximation under explicit network sparsity conditions. The results concern two distinct estimators. \ipfn predicts arm means using the current factual context, whereas the design-corrected estimator additionally requires an independent deployment experiment. This distinction connects the negative result in Proposition~\ref{prop:shrinkage} to Theorems~\ref{thm:finite} and~\ref{thm:clt}.

\subsection{Prior accuracy and fixed-mechanism bias}
A regional experiment presents one realized mechanism, even when a predictor was trained over many mechanisms. Can a predictor that is optimal over its training prior still be biased for that region's mechanism? The following elementary submodel answers this question exactly. It motivates a deployment correction.
\begin{proposition}[Prior shrinkage can increase fixed-mechanism risk]
\label{prop:shrinkage}
Let $Z\mid\theta\sim N(\theta,v)$, $v>0$, and let the training prior be $N(0,w)$, $w>0$. Its posterior mean is $f(Z)=\lambda Z$, where $\lambda=w/(w+v)$. At a fixed $\theta$,
\[
 \begin{aligned}
 \operatorname{Bias}_\theta(f)&=-(1-\lambda)\theta,\\
 R_\theta(f)&=\lambda^2v+(1-\lambda)^2\theta^2.
 \end{aligned}
\]
Consequently $R_\theta(f)>R_\theta(Z)=v$ whenever
$\theta^2>v(1+\lambda)/(1-\lambda)$.
\end{proposition}
Improving average prior risk does not establish uniform repeated-experiment improvement. For variants equipped with a factual normalization wrapper, Proposition~\ref{prop:scale} addresses the separate issue of outcome units.

\subsection{Exact correction and finite-sample control}
For a fixed graph and covariates, let $\mu_i(a)$ be the configuration-averaged mean in state $a$. Let $H$ be pilot information independent of the deployment treatment vector and deployment disturbances conditional on $(A,X)$. Conditional on $(H,A,X)$, freeze arbitrary arm surrogates $g_i(a)$ and positive candidate propensities $\bar\pi_i(a)$. These may come from an arm predictor applied to an independent pilot experiment on the same graph. For $\tau^{a,b}=N^{-1}\sum_i\{\mu_i(a)-\mu_i(b)\}$, define
\begin{equation}
 \begin{aligned}
 U_i(a)&=g_i(a)+\frac{I_i(a)}{\bar\pi_i(a)}\{Y_i^{\rm obs}-g_i(a)\},\\
 W_i^{a,b}&=U_i(a)-U_i(b),\\
 \widehat\tau_{\rm aug}^{a,b}&=N^{-1}\sum_iW_i^{a,b}.
 \end{aligned}
 \label{eq:augmented_estimator}
\end{equation}
All expectations below condition on $(H,A,X)$. This is a two-experiment guarantee. The \ipfn study conditions predictions on the deployment experiment's observed factual outcomes. Frozen training parameters leave those context-dependent predictions associated with deployment assignments and disturbances. The independent-pilot theorem therefore describes an additional deployment protocol, distinct from these predictive comparisons. The score in \eqref{eq:augmented_estimator} uses outcomes from all $N$ deployment units. The limited-outcome study in Appendix~\ref{app:phase6-sparse-dgp} evaluates prediction under a separate observation design.

Let $\Delta_N$ be the maximum graph degree. Join $i$ and $j$ in a dependency graph if their closed neighborhoods intersect, and let $D_N$ be its maximum degree. Under one-hop local interference, independent Bernoulli treatments, and independent disturbances, this is a dependency graph for the frozen-surrogate scores, and $D_N\leq\Delta_N^2$. Write $\|z\|_N^2=N^{-1}\sum_i z_i^2$.
\begin{theorem}[Product bias and finite network risk]
\label{thm:finite}
Suppose $\bar\pi_i(c)\geq\kappa>0$ for $c\in\{a,b\}$ and $\E[(W_i^{a,b})^2]\leq M^2$. Set $\delta_{\pi,c,i}=\bar\pi_i(c)-\pi_i(c)$ and $\delta_{g,c,i}=g_i(c)-\mu_i(c)$. Then
\begin{equation}
\begin{aligned}
 &\E\widehat\tau_{\rm aug}^{a,b}-\tau^{a,b}\\
 &\quad=N^{-1}\sum_i\left\{
 \frac{\delta_{\pi,a,i}\delta_{g,a,i}}{\bar\pi_i(a)}-
 \frac{\delta_{\pi,b,i}\delta_{g,b,i}}{\bar\pi_i(b)}\right\},
\end{aligned}
\label{eq:product_bias}
\end{equation}
\begin{equation}
\begin{aligned}
 &\E(\widehat\tau_{\rm aug}^{a,b}-\tau^{a,b})^2
 \leq\frac{M^2(D_N+1)}N\\
 &\quad +\kappa^{-2}
 \left(\sum_{c\in\{a,b\}}\|\delta_{\pi,c}\|_N\|\delta_{g,c}\|_N\right)^2 .
\end{aligned}
 \label{eq:finite_risk}
\end{equation}
With the known randomization propensities, the estimator is exactly unbiased for every fixed surrogate. The variance bound retains dependence from shared neighbors.
\end{theorem}
The surprise is the location of the learning error. Under the stated independent-pilot design and correct propensities, an inaccurate surrogate changes variance without introducing bias. The bound does not imply lower variance than Horvitz--Thompson (HT), F, or Lin. In a regional experiment, this means that a separately observed pilot can supply outcome predictions while the new assignment supplies the randomization correction.

\begin{figure*}[!t]
\centering
\resizebox{\linewidth}{!}{%
\begin{tikzpicture}[>=Stealth,node distance=5mm and 5mm, every node/.style={font=\small}, box/.style={draw=NavyBlue!50,rounded corners=2pt,align=center,text width=30mm,minimum height=13mm}]
\node[box] (a) {Configuration law\\$\mu_i(t,s)$};
\node[box,right=of a] (b) {Frozen arm predictor\\(iPFN)\\$g_i(t,s)$};
\node[box,right=of b] (c) {Independent pilot\\freeze $g$, deployment $I,Y$};
\node[box,right=of c] (d) {Corrected score\\$U=g+I(Y-g)/\pi$};
\draw[->] (a)--(b);\draw[->] (b)--(c);\draw[->] (c)--(d);
\node[align=center,below=7mm of a,text width=31mm] {Target identity\\Prop.~\ref{prop:configuration-count-refinement}};
\node[align=center,below=7mm of b,text width=30mm] {Prior shrinkage\\Prop.~\ref{prop:shrinkage}};
\node[align=center,below=7mm of c,text width=30mm] {Product bias and risk\\Thm.~\ref{thm:finite}};
\node[align=center,below=7mm of d,text width=30mm] {Sampling limit\\Thms.~\ref{thm:clt},\ref{thm:lower}};
\end{tikzpicture}%
}
\caption{The causal target, learned predictor, and randomization correction have distinct roles. The arrows identify the information needed to pass from stochastic arm prediction to the finite-sample and asymptotic guarantees.}
\label{fig:theory_flow}
\end{figure*}
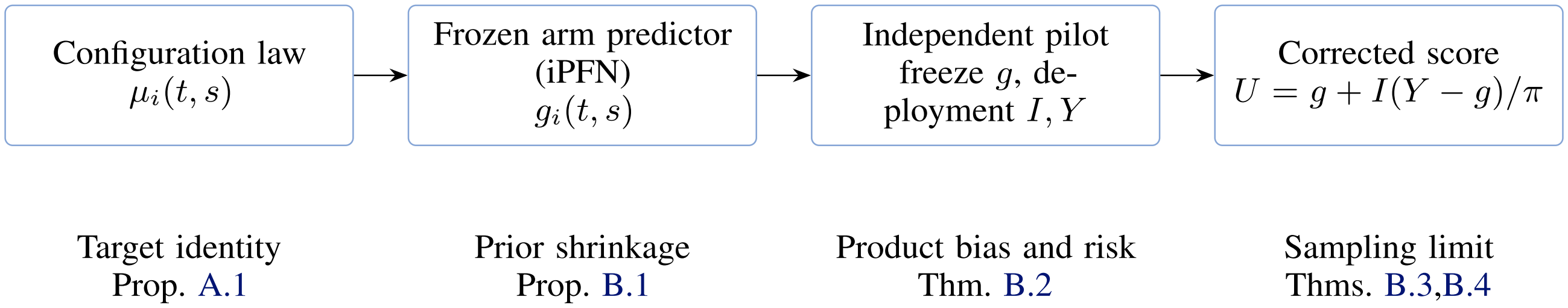

\subsection{Normal approximation and an irreducible sampling limit}
Unbiasedness describes the center. Inference also needs a sampling scale and a regularity condition on the network. The next result supplies a sufficient condition for normality of the corrected estimator. Its sparsity requirement is stronger than the finite-sample variance requirement, and its assumptions can be checked separately from prediction accuracy.
\begin{theorem}[A sufficient dependency-graph central limit theorem]
\label{thm:clt}
Use known propensities and the independent-pilot construction above. For the triangular array $\xi_{Ni}=W_i^{a,b}-\E W_i^{a,b}$, assume, for every integer $r\geq1$, $\sup_{N,i}\E|\xi_{Ni}|^r\leq C_r<\infty$. Suppose
$v_N=\operatorname{Var}(\sum_i\xi_{Ni})\geq cN$ for some $c>0$, and $D_N=o(N^{1/4})$. Then, along any conditional sequence satisfying these conditions,
\[
 \frac{N(\widehat\tau_{\rm aug}^{a,b}-\tau^{a,b})}{\sqrt{v_N}}
 \ \Longrightarrow\ N(0,1).
\]
If a positive variance estimator satisfies $\widehat v_N/v_N\to_p1$, substitution of $\widehat v_N$ preserves this limit.
\end{theorem}
This result uses classical dependency-graph cumulant reasoning \citep{janson1988normal}. It does not establish consistency of an arbitrary network-HAC estimator. The variance condition must be justified for the chosen design. In particular, ordinary random folds do not make graph-dependent observations independent.

\begin{theorem}[A parametric lower bound contained in the model]
\label{thm:lower}
Consider the no-interference submodel $T_i\overset{\rm iid}{\sim}\mathrm{Bernoulli}(1/2)$ and $Y_i=\theta T_i+\epsilon_i$, with independent $\epsilon_i\sim N(0,\sigma^2)$, $\sigma>0$. For every estimator based on $(T_i,Y_i)_{i=1}^N$,
\[
 \sup_{\theta\in\mathbb R}\E_\theta(\widehat\theta-\theta)^2
 \geq \frac{\sigma^2}{8N}.
\]
For any larger model whose target restricts to $\theta$ on this submodel, its minimax mean-square risk has the same lower bound. This includes the average direct and total effects defined here. The spillover effect is identically zero in this submodel and is not covered by this reduction.
\end{theorem}
Theorem~\ref{thm:lower} establishes a sampling barrier in the stated experiment with $N$ observed outcomes. A sharp bound for the separate limited-outcome experiment would require an analysis in its observation budget $m$, and a graph-dependent bound would require a different submodel. Together, the three results specify what additional information and sparsity make exact correction and asymptotic inference possible. Predictive risk for \ipfn remains an empirical quantity.

\subsection{Outcome units and coherent causal queries}
\ipfn returns common state means, so total equals direct plus treated spillover by cancellation. For a variant with a factual-only normalization wrapper, the following proposition adds an exact unit-transformation property to this common decomposition.
\begin{proposition}[Affine outcome-unit equivariance]
\label{prop:scale}
Let $c(y)$ and $s(y)>0$ satisfy $c(ay+b)=ac(y)+b$ and $s(ay+b)=as(y)$ for $a>0$. Apply an arbitrary deterministic predictor $Q$ to the normalized factual outcomes $(y-c(y))/s(y)$ and reconstruct arm predictions as $\widehat\mu=c(y)+s(y)Q$. Keeping all other inputs unchanged gives
\[
 \begin{aligned}
 \widehat\mu(ay+b)&=a\widehat\mu(y)+b,\\
 \widehat\tau^r(ay+b)&=a\widehat\tau^r(y).
 \end{aligned}
\]
\end{proposition}
The proposition concerns affine changes of the outcome vector supplied to the wrapper. Using the factual standard deviation gives the stated scale law on nonconstant contexts. A zero-variance fallback requires separate treatment. The \ipfn implementation conditions its learned Gaussian prior directly on observed outcomes in their original units and does not apply this wrapper. Its algebraic contrast coherence holds independently of the wrapper property.

\subsection{Risk of individual predictions}
\label{app:ite-risk}

Fix the network, covariates, assignment and nested observation sets $O\subseteq O'$ independently of the random coefficients and noise. For an individual contrast $\tau$ in the fitted mixture, let $u$ and $v$ be its posterior expectations given $Y_O$ and $Y_{O'}$, respectively. Since $u$ is measurable given $Y_{O'}$ and $\E[\tau-v\mid Y_{O'}]=0$, the cross term in $\E[(\tau-v+v-u)^2]$ vanishes. Subtracting $\E[(\tau-v)^2]$ gives
\[
 \E[(\tau-u)^2]-\E[(\tau-v)^2]=\E[(v-u)^2]\ge 0 .
\]
This identity averages over the fitted prior and noise. It does not guarantee a risk reduction for every fixed mechanism.

\paragraph{When do individual estimates help?}
\label{sec:gain}
For one effect, compare the vector of predictions $f$ with the rule that assigns its average $\bar f$ to every node. They give the same estimated population effect. Write $Pv=v-\bar v\mathbf{1}$ for centering over the $N$ nodes and let $\|v\|_N^2=N^{-1}\sum_i v_i^2$. For the true effect vector $\tau$, define the gain in mean squared error by
\[
 G=\|\tau-\bar f\mathbf 1\|_N^2-\|\tau-f\|_N^2.
\]
\begin{proposition}[Gain from individual prediction]
\label{prop:individual-gain}
Let $f$ be a function of the observed data $\mathcal D_O$ and let $a=\E_*[\tau\mid \mathcal D_O]$ under the test distribution, with finite second moments. Then
\begin{equation}
 \E_*[G\mid\mathcal D_O]=\|Pa\|_N^2-\|P(f-a)\|_N^2 .
 \label{eq:gain}
\end{equation}
\end{proposition}
\begin{proof}
The common mean error cancels. Expanding the two squares gives $G=2(P\tau)^\top Pf/N-\|Pf\|_N^2$. Take conditional expectations and complete the square.
\end{proof}
Under the fitted model, the posterior mean has $a=f$ and the gain equals $\|Pf\|_N^2$ in expectation conditional on the data. Under a change in the response mechanism, errors in predicting how nodes differ can exceed the predictable variation itself. Section~\ref{sec:exp-extensions} compares both rules on the same assignments.

\subsection{Proofs of the statistical results}
\label{app:proofs}
The finite identities proved in Appendix~\ref{app:finite-design-identities} establish the target and the augmentation expectation. This section supplies the remaining risk and limit arguments. Every result conditions on the graph, covariates, and independent pilot as specified in Appendix~\ref{app:statements}.

\subsubsection{Proof of Proposition~\ref{prop:shrinkage}}
Multiplying the normal likelihood by the normal prior and completing the square gives posterior precision $v^{-1}+w^{-1}$ and posterior mean $(v^{-1}+w^{-1})^{-1}Z/v=wZ/(w+v)$. Write $Z=\theta+\eta$, where $\E\eta=0$ and $\E\eta^2=v$. Then $f(Z)-\theta=-(1-\lambda)\theta+\lambda\eta$. Taking first and second moments yields the two identities. Subtracting $v$ from the risk gives $(1-\lambda)\{(1-\lambda)\theta^2-(1+\lambda)v\}$, whose sign gives the assertion. No limit or approximation is used.\hfill$\square$

\subsubsection{Proof of Theorem~\ref{thm:finite}}
By conditional independence of $H$ from deployment assignments and disturbances, $\E I_i(c)=\pi_i(c)$ and $\E[I_i(c)Y_i^{\rm obs}]=\pi_i(c)\mu_i(c)$. The frozen $g_i(c)$ and $\bar\pi_i(c)$ can be taken outside the expectation. Hence
\[
 \E U_i(c)-\mu_i(c)
 =g_i(c)-\mu_i(c)+\frac{\pi_i(c)}{\bar\pi_i(c)}\{\mu_i(c)-g_i(c)\}
 =\frac{\delta_{\pi,c,i}\delta_{g,c,i}}{\bar\pi_i(c)}.
\]
Subtract the two arms and average. This proves~\eqref{eq:product_bias}. Applying the triangle and Cauchy--Schwarz inequalities gives
\[
 |\E\widehat\tau_{\rm aug}^{a,b}-\tau^{a,b}|
 \leq\kappa^{-1}\sum_{c\in\{a,b\}}\|\delta_{\pi,c}\|_N\|\delta_{g,c}\|_N.
\]
Each score is a function of the treatments in $\{i\}\cup\mathcal N(i)$ and the disturbance at $i$, with fixed coefficients conditional on the pilot. Disjoint closed neighborhoods use disjoint independent primitive random variables. Thus collections with no connecting edges in the specified dependency graph are independent, not merely uncorrelated. A radius-two neighborhood contains at most $1+\Delta_N+\Delta_N(\Delta_N-1)=1+\Delta_N^2$ vertices, proving $D_N\leq\Delta_N^2$.

For all $i,j$, Cauchy--Schwarz gives
$|\operatorname{Cov}(W_i,W_j)|\leq\sqrt{\operatorname{Var}(W_i)\operatorname{Var}(W_j)}\leq M^2$.
Covariance is zero for nonadjacent distinct indices. There are at most $N(D_N+1)$ ordered pairs consisting of an index and itself or one of its dependency neighbors. Therefore
\[
 \operatorname{Var}\left(N^{-1}\sum_i W_i\right)
 =N^{-2}\sum_{i,j}\operatorname{Cov}(W_i,W_j)
 \leq M^2(D_N+1)/N.
\]
The exact bias--variance decomposition and the preceding bias bound prove~\eqref{eq:finite_risk}. If both candidate propensities equal their design values, each bias summand is zero.\hfill$\square$

\subsubsection{Proof of Theorem~\ref{thm:clt}}
We give the cumulant argument to make the required growth condition explicit. For a fixed integer $r\geq3$, the joint cumulant of $r$ random variables is
\[
 \operatorname{cum}(V_1,\ldots,V_r)
 =\sum_{\mathcal P}(|\mathcal P|-1)!(-1)^{|\mathcal P|-1}
   \prod_{B\in\mathcal P}\E\prod_{j\in B}V_j,
\]
where $\mathcal P$ ranges over partitions of $[r]$. The assumed uniform moments and H\"older's inequality bound the absolute value of every such cumulant of the $\xi_{Ni}$ by a finite constant depending only on $r$. If the graph on the $r$ positions, joining positions whose indices are equal or dependency-adjacent, is disconnected, the corresponding groups of variables are independent. The joint cumulant then vanishes. This follows directly by expanding the displayed partition formula, or by differentiating the logarithm of the joint moment-generating formal power series through order $r$.

For a connected tuple of $r$ positions, its position graph contains a spanning tree. There are $r^{r-2}$ labeled trees. For any such tree, choose the index at its first position in $N$ ways, orient the tree away from that position, and choose the index at each subsequent position in at most $D_N+1$ ways. The additional choice allows equal indices. Thus at most $r^{r-2}N(D_N+1)^{r-1}$ tuples contribute to the cumulant of the sum. Multilinearity gives
\[
 \left|\operatorname{cum}_r\left(\frac{\sum_i\xi_{Ni}}{\sqrt{v_N}}\right)\right|
 \leq K_r\frac{N(D_N+1)^{r-1}}{v_N^{r/2}}
 \leq K'_r N^{1-r/2}(D_N+1)^{r-1}.
\]
For $r=3$ this converges to zero because $(D_N+1)^2/\sqrt N\to0$. For $r>3$, $D_N+1=o(N^{1/4})$ makes the last expression $o(N^{(3-r)/4})$, which also tends to zero. The first two cumulants of the standardized sum are exactly zero and one. The moment--cumulant formula therefore implies convergence of every moment to its standard normal value. Standard normal moments determine their distribution. Their even moments satisfy Carleman's condition. The second moment gives tightness. The method of moments then yields the asserted distributional convergence. This is the classical dependency-graph reasoning underlying~\citet{janson1988normal}.

With correct propensities, Theorem~\ref{thm:finite} gives $\sum_i\E W_i=N\tau^{a,b}$, so the standardized sum equals the statistic in the theorem. If $\widehat v_N/v_N\to_p1$, multiplication by $\sqrt{v_N/\widehat v_N}\to_p1$ and Slutsky's theorem give the studentized result.\hfill$\square$

\subsubsection{Proof of Theorem~\ref{thm:lower}}
Let $h=\sigma/\sqrt{2N}$ and consider $\theta_+=h$ and $\theta_-=-h$. The treatment distribution is the same at both parameter values. Conditional on a treatment vector, Gaussian outcome laws have common variance and mean separation $2hT_i$. The chain rule for relative entropy therefore gives
\[
 \operatorname{KL}(P_+,P_-)
 =\sum_i\E\frac{(2hT_i)^2}{2\sigma^2}
 =Nh^2/\sigma^2=1/2.
\]
Pinsker's inequality implies $\|P_+-P_-\|_{\rm TV}\leq1/2$. Given any estimator, define a test choosing the plus parameter when $\widehat\theta\geq0$. An incorrect choice implies squared estimation error at least $h^2$. The sum of the two testing error probabilities is at least $1-\|P_+-P_-\|_{\rm TV}$. Consequently,
\[
 \max_{u\in\{+,-\}}\E_u(\widehat\theta-\theta_u)^2
 \geq\frac{h^2}{2}\{1-\|P_+-P_-\|_{\rm TV}\}
 \geq h^2/4=\sigma^2/(8N).
\]
Taking the supremum over all real parameters can only increase this maximum. The inequality holds for every estimator, so taking their infimum preserves the lower bound. For a larger model with a target that equals $\theta$ on this submodel, restricting its supremum to the same two distributions gives the identical bound. In the no-interference submodel, $\mu_i(t,s)=\theta t$, so the average direct and total effects both equal $\theta$, whereas spillover equals zero. The bound permits a fixed pretrained estimator or independent auxiliary randomness, since appending parameter-independent information changes neither relative entropy nor the testing argument. A pilot sampled from the same unknown deployment parameter supplies additional information and must be counted in the sample size.\hfill$\square$

\subsubsection{Proof of Proposition~\ref{prop:scale}}
The normalized input at $ay+b$ is $(ay+b-ac(y)-b)/(as(y))=(y-c(y))/s(y)$. Thus the deterministic predictor returns exactly the same normalized state predictions. Reconstruction gives $ac(y)+b+as(y)Q=a\{c(y)+s(y)Q\}+b$. Subtraction cancels the common shift. This proves the two assertions. The argument requires a positive scale and its stated transformation law.\hfill$\square$

\FloatBarrier
\section{Population-composition model and limited outcome observation}
\label{app:phase6-sparse-dgp}
We evaluate \ipfn on 31 configurations with $N=500$ nodes, 20 pretreatment covariates per node and $m\in\{50,125,250\}$ observed outcomes. Table~\ref{tab:graph-extensions-summary} summarizes all configurations. The matched comparisons on the five group sizes and three bipartitions use $m=50$.

\subsection{Graph structure in the seven reference families}
\label{app:phase6-sparse-graphs}
The seven reference families use undirected graphs without self-loops. All three
graph variants retain the nearest-neighbor ring
$\{\{i,i+1\}:i\in\{0,\ldots,N-1\}\}$, with indices interpreted modulo $N$.
Consequently every node has positive degree and the graph is connected by
construction. The WS, ER, and SBM abbreviations below refer to the following
ring-backbone variants.

For WS with parameter $k\in\{4,8\}$, first add the undirected ring edges
$\{i,i+\ell\}$ for $\ell=2,\ldots,k/2$ and
$i=0,\ldots,N-1$, in that order. Process these additional edges in the same
order. Independently with probability $0.15$, replace $\{i,i+\ell\}$ by
$\{i,j\}$, where $j$ is uniform among the current nonneighbors of $i$ other
than $i$ itself. The candidate set is formed before removing the original
edge. An empty candidate set leaves the edge unchanged. The backbone edges
are retained throughout. Rewiring preserves the total number of edges and
hence the mean degree $k$, while individual degrees can differ.

For ER and SBM, let $\mathcal U$ contain all unordered pairs absent from the
ring. For each $\{i,j\}\in\mathcal U$, independently add an edge with probability
\begin{equation}
 p_{ij}=\frac{N(k-2)}{2}\frac{w_{ij}}
 {\sum_{\{u,v\}\in\mathcal U}w_{uv}}.
 \label{eq:phase6-ring-edge-probability}
\end{equation}
ER uses $w_{ij}=1$. SBM divides the node indices into two consecutive blocks
of 250 nodes and uses $w_{ij}=4$ within a block and $w_{ij}=1$ between blocks.
The registered probabilities are at most one, and the expected mean degree
is $k$. These laws include deterministic ring edges, so they differ from
textbook independent-edge graphs subsequently conditioned on connectivity.

\begin{table}[!ht]
\centering\small\renewcommand{\arraystretch}{1.08}
\caption{The seven reference families in Table~\ref{tab:compact-named-effects}. Each contributes 12 mechanisms with 500 nodes and three nested observation sets. The degree parameter is the mean degree for WS and the expected mean degree for ER and SBM.}
\label{tab:phase6-sparse-family-grid}
\begin{tabular}{clccl}
\toprule
Family & Graph variant & Degree parameter & Noise SD & Representation\\
\midrule
0 & WS  & 4 & 1 & Shared nonlinear\\
1 & WS  & 4 & 2 & Shared nonlinear\\
2 & WS  & 8 & 1 & Shared nonlinear\\
3 & ER  & 4 & 1 & Shared nonlinear\\
4 & SBM & 4 & 1 & Shared nonlinear\\
5 & WS  & 4 & 1 & Unshared nonlinear\\
6 & WS  & 8 & 1 & Shared linear\\
\bottomrule
\end{tabular}
\end{table}
\subsection{Population covariates and mechanism-level coefficients}
\label{app:phase6-sparse-covariates}
Draw an independent population location
$\ell\sim\mathcal N(0,0.8^2I_{20})$ for each mechanism. Conditional on $\ell$,
draw $\varepsilon_i^X\overset{\rm iid}{\sim}\mathcal N(0,I_{20})$ and set
\begin{equation}
 X_i=\ell+0.6\varepsilon_i^X,\qquad i=1,\ldots,N.
 \label{eq:phase6-population-covariates}
\end{equation}
Each marginal covariance is $I_{20}$ and distinct
nodes have covariance $0.64I_{20}$. The simulator applies no population-specific centering.

Let $P\in\mathbb R^{20\times2}$ be the orthonormal matrix obtained from the
reduced QR factorization of a standard Gaussian matrix, using the fixed
representation seed 2026101604. The shared nonlinear families use this same
$P$ across mechanisms. Set $z_i^{\rm sim}=P^\top X_i$ and
\begin{equation}
 h_i=\bigl(\tanh(1.5z_{i1}^{\rm sim}),\ \sin(1.5z_{i2}^{\rm sim}),\
                 \tanh(z_{i1}^{\rm sim}z_{i2}^{\rm sim})\bigr)^\top.
 \label{eq:phase6-hidden-nonlinear}
\end{equation}
The unshared nonlinear family draws a fresh Gaussian-QR projection for each
mechanism and uses the same three functions. The shared linear family uses
the common $P$ and replaces the three functions by
$h_i=(z_{i1}^{\rm sim},z_{i2}^{\rm sim},(z_{i1}^{\rm sim}+z_{i2}^{\rm sim})/\sqrt2)^\top$.
The projection, population location, and hidden $h_i$ are generator
quantities. Deployment estimators receive the raw $X$ and graph rather than
these quantities.

Write the 25-dimensional mechanism coefficient vector in blocks as
\[
 \beta=(\beta_b^\top,\beta_\tau^\top,\beta_\gamma^\top,
              \beta_\eta^\top,\rho^\top,\zeta^\top)^\top,
 \qquad (\dim\beta_b,\dim\beta_\tau,\dim\beta_\gamma,\dim\beta_\eta,\dim\rho,\dim\zeta)
              =(7,4,4,4,3,3).
\]
Independently of the graph and covariates, draw
$\beta\sim\mathcal N(m_\beta,\Sigma_\beta)$. Its only nonzero means are
$\E\beta_{\tau,0}=\E\beta_{\gamma,0}=0.6$, where coordinate zero denotes the
intercept. The marginal standard deviations, in block order, are
\begin{align*}
 s_b&=(0.5,\ (0.8/\sqrt3)\mathbf1_3^\top,
                         \ (0.35/\sqrt3)\mathbf1_3^\top)^\top,\\
 s_\tau=s_\gamma&=(0.5,\ (0.7/\sqrt3)\mathbf1_3^\top)^\top,\\
 s_\eta&=(0.25,\ (0.35/\sqrt3)\mathbf1_3^\top)^\top,\qquad
 s_\rho=(0.4/\sqrt3)\mathbf1_3,\qquad
 s_\zeta=(0.2/\sqrt3)\mathbf1_3.
\end{align*}
The diagonal of $\Sigma_\beta$ is the squared concatenated standard-deviation
vector. The only nonzero off-diagonal entries are
\begin{equation}
 \operatorname{Cov}(\beta_{\tau,j},\beta_{\gamma,j})
       =0.35\,s_{\tau,j}s_{\gamma,j},\qquad j=0,1,2,3.
 \label{eq:phase6-coefficient-covariance}
\end{equation}

\subsection{Structural outcomes and exact stochastic-arm truth}
\label{app:phase6-sparse-response}
Let $\bar h_i=d_i^{-1}\sum_jA_{ij}h_j$ and
$u_i^{\rm sim}=(1,h_i^\top)^\top$. Define
\[
 b_i=(1,h_i^\top,\bar h_i^\top)\beta_b,\qquad
 (\tau_i^{\rm sim},\gamma_i,\eta_i)
   =(u_i^{\rm sim})^\top[\beta_\tau,\beta_\gamma,\beta_\eta].
\]
For a full assignment vector $\vect t$, put
$E_i(\vect t)=d_i^{-1}\sum_jA_{ij}t_j$ and
$J_i(\vect t)=d_i^{-1}\sum_jA_{ij}t_jh_j$. The noise-free response is
\begin{equation}
 y_i(\vect t)=b_i+t_i\tau_i^{\rm sim}+(\gamma_i+t_i\eta_i)E_i(\vect t)
                    +\rho^\top J_i(\vect t)+t_i\zeta^\top J_i(\vect t).
 \label{eq:phase6-structural-outcome}
\end{equation}
The final two terms retain treated-neighbor identities. Thus equal treated
proportions can yield different outcomes. Each repeat draws independent
$T_i\overset{\rm iid}{\sim}\mathrm{Bernoulli}(1/2)$ and
$\epsilon_i\overset{\rm iid}{\sim}\mathcal N(0,\sigma^2)$, where $\sigma$
is the row-specific value in Table~\ref{tab:phase6-sparse-family-grid}, and
sets $Y_i^{\rm obs}=y_i(\vect T)+\epsilon_i$. The stored factual outcomes are
float32. A mechanism fixes the graph, $X$, population location, projection,
coefficients, and response surface across its repeats.

For $s\in\{0,1\}$, let $\mathcal K_i^s$ be the majority-count set defined in
the main text and write
\begin{equation}
 e_{is}=\E(E_i\mid S_i=s)=
 \frac{\sum_{k\in\mathcal K_i^s}(k/d_i)\binom{d_i}{k}}
      {\sum_{k\in\mathcal K_i^s}\binom{d_i}{k}}.
 \label{eq:phase6-exact-exposure}
\end{equation}
Conditional exchangeability under the reference design gives
$\E\{J_i(\vect T)\mid S_i=s\}=e_{is}\bar h_i$. Consequently the exact
noise-free mean for arm $a=(t,s)$ is
\begin{equation}
 \mu_i(t,s)=b_i+t\tau_i^{\rm sim}+
       e_{is}\{\gamma_i+t\eta_i+(\rho+t\zeta)^\top\bar h_i\}.
 \label{eq:phase6-exact-arm-truth}
\end{equation}
The simulator computes this expression in float64, in arm order
$(00,01,10,11)$. It uses no Monte Carlo approximation to the arm truth.
Direct, treated spillover, and total effects are the contrasts $(10-00)$,
$(11-10)$, and $(11-00)$, respectively. Both individual predictions and their
population averages target all 500 nodes.

\subsection{Nested observation sets and repeated assignments}
\label{app:phase6-sparse-masks}
For each mechanism we draw one uniform permutation $\Pi$ of all 500 nodes independently of the network, covariates, treatment assignments and noise. At budget $m$, we observe outcomes on $O_m=\{\Pi_1,\ldots,\Pi_m\}$. Thus $O_{50}\subset O_{125}\subset O_{250}$ and
\[
 \Pr(i\in O_m)=\frac{m}{500},\qquad
 \Pr(i,j\in O_m)=\frac{m(m-1)}{500\cdot499}\quad(i\ne j).
\]
Each $O_m$ stays fixed over repeated assignments within a mechanism. At each budget all methods receive the same full-network $X,A,\vect T$ and the same $m$ observed outcomes. The estimator receives five arrays, \texttt{x}, \texttt{adjacency}, \texttt{treatment},
\texttt{observed\_indices}, and \texttt{outcomes\_observed}. The last array
contains exactly $m$ outcome entries. Full outcomes, placeholders for missing
outcomes, oracle means, coefficients, and hidden representations are excluded
from that interface. We score the predictions against the separately stored intervention means.

\FloatBarrier
\section{Experimental protocol and supplementary evidence}
\label{app:experimental-protocol}
\subsection{Training, model selection and inference}
\label{app:prediction-training}
\paragraph{Simulation design.}
We pretrain one predictor on 1,972 mechanisms spanning nine network sizes ($N=20,40,50,80,100,200,300,400,500$). The training set contains 1,024 auxiliary mechanisms, 660 general network mechanisms, 144 disjoint group mechanisms and 144 bipartite mechanisms. We use 474 separate mechanisms for validation. Both splits exclude groups of size 100 and bipartitions with a smaller side of one quarter of the population.

\paragraph{Covariates.}
For the two-dimensional projection, we standardize covariates using the 1,024 auxiliary training mechanisms. Within each mechanism we center the standardized covariates and the three simulated individual contrasts, forming matrices $Z$ and $U$. We compute $B=(Z^\top Z+I)^{-1}Z^\top U$ and take the leading two eigenvectors of the average of $BB^\top$ across mechanisms. At prediction time we apply the training standardization and the corresponding rows of the fixed projection to the $p$ active coordinates. Only the raw branch uses zero padding. This supervised projection is distinct from the latent projection used to generate responses.

\paragraph{Optimization.}
Each training mechanism supplies eight assignments. We alternate, by mechanism and epoch, between a full 20-dimensional input and an input with $p$ drawn from 1 to 19. For the reduced input the simulator recomputes the response and targets. Training and validation use all factual outcomes. Let $e_{air}$ denote the error for assignment $a$, node $i$ and contrast $r$, and let $\bar e_{ar}$ average over nodes. The variance penalty in \eqref{eq:training-loss} is the mean over nodes and contrasts of $\operatorname{Var}_a(e_{air})$ plus the mean over contrasts of $\operatorname{Var}_a(\bar e_{ar})$, both with divisor eight. Each auxiliary mechanism receives one eighth of the weight of each remaining mechanism, normalized to mean one over training.

We use AdamW with weight decay $10^{-5}$ and learning rates $10^{-2}$ for $\log(1+\gamma)$ and $10^{-3}$ for other parameters. A plateau scheduler halves these rates with patience seven. Batches contain four mechanisms of equal size. With seed 120613 we take 493 updates per epoch for 60 epochs. For each validation mechanism we average the six effect MSEs over 12 assignments and weight the two feature widths equally. We average within each validation stratum, then give the 36 strata at the six smaller training sizes a combined weight of $2/3$ and the 75 strata at sizes 300, 400 and 500 a combined weight of $1/3$. Each stratum within a size range receives the same weight. Validation loss first attains its minimum at epoch 31. We freeze this checkpoint for deployment.

\begin{algorithm}[!ht]
\small
\caption{Full-network queries from limited factual outcomes}
\label{alg:ni_pfn}
\begin{algorithmic}[1]
\REQUIRE $X,A,\vect T,O,Y_O$, reference policy, frozen representation and prior parameters
\STATE Validate the five observed arrays and the graph. Compute degrees and factual exposures.
\STATE Compute full-network graph-environment and raw-covariate representations.
\FOR{each representation}
\STATE Form factual dictionary rows and four all-node stochastic query dictionaries.
\STATE Restrict factual rows to $O$ and construct the proper target-aligned prior.
\STATE Condition each Gaussian noise component on $Y_O$ and compute its $m$-dimensional evidence.
\ENDFOR
\STATE Average component query means using the factual evidence weights.
\STATE Return coherent individual contrasts and their averages over all $N$ nodes.
\end{algorithmic}
\end{algorithm}

\FloatBarrier
\subsection{Observation design and performance measures}
\label{app:metrics}
We use test seed 20261217. Each of the seven reference families contributes 12 independent mechanisms. We draw 12 assignments for 76 mechanisms and 11 for the remaining eight, for a total of 1,000. Across assignments we redraw treatments and noise, keeping the graph, covariates, response function and observed node set fixed within each mechanism. For each contrast, let $L_{fa}$ be the mean squared error over the evaluation nodes for assignment $a$ in family $f$. For average effects, $L_{fa}$ is instead the squared error of the network average. With $n_f$ assignments in family $f$, we report
\[
 \mathrm{RMSE}=\left\{\frac{1}{7}\sum_{f=0}^{6}
 \frac{1}{n_f}\sum_{a=1}^{n_f} L_{fa}\right\}^{1/2}.
\]
We use the same 1,000 assignments at each budget. The three nested observation sets thus yield 3,000 inputs from 84 independent mechanisms. We score individual effects on all 500 nodes. Table~\ref{tab:compact-named-effects} reports the 250-outcome comparison.

At $m=50$, the six methods in panel A of Table~\ref{tab:compact-named-effects} use the same 1,000 assignments. Across the seven families and three effects, \ipfn has the lowest RMSE in 15 of 21 comparisons for individual effects and 12 of 21 for average effects. With 50, 125 and 250 outcomes observed, pooled individual total-effect RMSE is 0.5031, 0.4121 and 0.3490, respectively.
\subsection{Estimators and contrast support}
\label{app:baseline-catalog}
\label{app:wide-priors}
At each budget, the 36 controls and AIPW use the same 1,000 assignments from the seven reference families. Thirty external controls estimate individual direct effects. All except CausalPFN also estimate individual spillover and total effects. AIPW estimates average effects only. The neural methods in Table~\ref{tab:compact-named-effects} are evaluated separately.

\paragraph{Design weights and outcome models.}
For $a=(t,s)$ let $w_i(a)=\mathbf{1}\{i\in O,(T_i,S_i)=a\}/[(m/N)\pi_i(t,s)]$. Horvitz--Thompson divides $\sum_{i\in O}w_i(a)Y_i^{\rm obs}$ by $N$ and H\'ajek by the sum of arm weights. Augmented inverse probability weighting (AIPW) adds the Horvitz--Thompson estimate of the mean residual to the mean prediction over all nodes,
\[
 \widehat\mu_{\rm AIPW}(a)=\frac{1}{N}\sum_{i=1}^N g_i(a)
 +\frac{1}{N}\sum_{i\in O}w_i(a)\{Y_i^{\rm obs}-g_i(a)\}.
\]
The factor $m/N$ accounts for uniform outcome sampling independent of treatment and noise. With full observation and known arm probabilities, this is the arm average in \eqref{eq:augmented_estimator}.
For each arm, we fit a ridge pilot on 1,600 independent mechanisms with eight assignments each. We use 20 covariates, their neighbor means and degree, with unit penalty on standardized slopes. The pilot stays fixed across tests. Unbiasedness averages over assignments and observation sets.

F and Lin use the same weights and population-centered covariates. We check whether the contrast lies in the fitted row space (relative tolerance $10^{-5}$, relative singular value cutoff $10^{-6}$). With 50 outcomes, Lin with 20 covariates has no estimable contrast.

\subsection{Broader controls and the size of the remaining gaps}
For each family, budget and effect we retain controls supporting every assignment. For each of 12 mechanisms, we subtract the \ipfn MSE from the control MSE and weight the difference by the number of assignments relative to the family mean. One-sided paired $t$ tests use these 12 differences. We apply one Holm correction to 5,481 tests across both effect levels, all families and all budgets. These comprise 4,095 comparisons with external controls, including AIPW, and 1,386 with 11 other internal models. Only external controls enter the win counts in Table~\ref{tab:matched-controls}.

The classical controls are HT, H\'ajek, F, Lin, F-z2, Lin-z2, CausalPFN and non-interference OLS. Against the strongest supported control in this group, \ipfn has lower RMSE in 61 of 63 individual and 62 of 63 average effect comparisons. The reduction reaches 5\% in 61 comparisons at each level.

\paragraph{Comparison with the full set of controls.}
In addition to the classical controls and AIPW, we include linear, polynomial and radial basis function models, kernel mixtures, graph-based models and ridge regressions on frozen features. The kernel prior and calibrated kernel in Table~\ref{tab:compact-named-effects} correspond to the population and sparse-calibrated mixtures in Table~\ref{tab:arms}.

\begin{table}[!ht]\centering\small\setlength{\tabcolsep}{6pt}
\renewcommand{\arraystretch}{1.08}
\caption{Comparison with the strongest eligible external control in each of $7\times3\times3=63$ cells per effect level. The 36 controls include HT and H\'ajek. AIPW enters the average-effect comparisons only. The $5\%$ + Holm column requires a reduction of at least $5\%$ and significance against every eligible control after joint correction.}\label{tab:matched-controls}
\begin{tabular}{lrrrr}\toprule
Level & Point wins & $\geq5\%$ wins & 5\% + Holm & Largest RMSE loss\\\midrule
ITE & 45/63 & 18/63 & 0/63 & 29.31\% \\
ATE & 25/63 & 2/63 & 0/63 & 13.89\% \\
\bottomrule\end{tabular}
\end{table}

Table~\ref{tab:matched-controls} reports 45 individual and 25 average effect wins across 63 comparisons at each level. No cell meets both the 5\% threshold and the Holm criterion. The largest individual-effect loss occurs for the direct effect under the shared linear representation at $m=250$. The largest average-effect loss occurs for treated spillover on the degree-four ER graph at $m=50$. When the 11 internal models also compete, \ipfn wins 6 of 63 ITE and 10 of 63 ATE comparisons, with no reductions of at least 5\%. After pooling across families, \ipfn ranks first in one of nine ATE comparisons. Its RMSE exceeds the minimum by 0.4--4.0\% across the nine pooled ITE comparisons.

\subsection{Outcome-regression recovery}
Errors in two arm means can cancel when we take their difference. We therefore evaluate the four noise-free intervention means separately. Within each mechanism we first average squared errors over the three observation budgets. We weight the seven families equally and draw 10,000 stratified bootstrap samples of mechanisms for pointwise intervals.

Table~\ref{tab:arms} reports selected methods. We rank 28 external controls and 12 internal models on the same 3,000 inputs. The second row shows the Bayesian variant with the lowest pooled RMSE. Fixed-subspace Bayes ranks first for each arm and across all four arms (0.3574). Learnable-subspace Bayes ranks second overall (0.3577) and \ipfn ranks tenth (0.3765).

\begin{table}[!ht]\centering\small\setlength{\tabcolsep}{4pt}
\renewcommand{\arraystretch}{1.08}
\caption{Outcome-regression RMSE and pooled pointwise 95\% interval. Bold blue cells mark the best value among all 40 eligible estimators. The last column gives the pooled rank among these estimators. Dashes indicate unavailable means or ranks. We do not reconstruct missing arm means from effect contrasts.}\label{tab:arms}
\begin{tabular}{lcccccc}\toprule
Method & $\mu_{00}$ & $\mu_{01}$ & $\mu_{10}$ & $\mu_{11}$ & \makecell{All four\\{}[95\% interval]} & Rank\\\midrule
\ipfn & 0.322 & 0.357 & 0.378 & 0.439 & \makecell{0.377\\{}[0.355,0.399]} & 10 \\
\makecell[l]{Fixed-subspace\\Bayes} & \cellcolor{blue!18}\textbf{0.307} & \cellcolor{blue!18}\textbf{0.339} & \cellcolor{blue!18}\textbf{0.355} & \cellcolor{blue!18}\textbf{0.419} & \cellcolor{blue!18}\makecell{\textbf{0.357}\\{}[0.340,0.376]} & 1 \\
\makecell[l]{Population kernel--\\linear mixture} & 0.326 & 0.367 & 0.377 & 0.453 & \makecell{0.384\\{}[0.366,0.401]} & 14 \\
\makecell[l]{Sparse-calibrated\\kernel--linear mixture} & 0.320 & 0.357 & 0.376 & 0.449 & \makecell{0.378\\{}[0.361,0.398]} & 11 \\
CausalPFN (direct only) & 0.734 & \textemdash & 0.764 & \textemdash & \textemdash & \textemdash \\
Non-interference OLS & \textemdash & \textemdash & \textemdash & \textemdash & \textemdash & \textemdash \\
\bottomrule\end{tabular}
\end{table}
\FloatBarrier
\subsection{Baseline implementations and intervention queries}
\label{app:adapters}
We compare estimators of the same stochastic contrasts. All adapters have access to $X,A,\vect T$ on the full graph. Only nodes in $O$ contribute observed outcomes. The two kernel controls are our own implementations. The neural estimators use adaptations to sparse outcomes and to the arm definition in Section~\ref{sec:Problem_setup}. The results characterize those adaptations.

\paragraph{What the kernel controls share with \ipfn.}
Both use the factual and intervention rows of \eqref{eq:j-dictionary} and \eqref{eq:j-query} with their own feature maps and column scales. For standardized covariates $z$, the nonlinear map uses two projected coordinates $u$ and a finite radial basis expansion
\[
 k_j(u)=\exp\{-\|u-c_j\|^2/(2\ell^2)\},\qquad \psi(u)=k(u)^\top B .
\]
The projection, centers, basis, coefficient priors and feature scales are fixed across experiments. The factual prediction uses $d_i^{-1}\sum_j A_{ij}T_j v_j$ for the chosen feature $v_j$. The query uses $e_{is}\bar v_i$. Each component conditions its Gaussian prior on the $m$ factual rows and weights its four predictions by the component's posterior probability. The methods differ in the features and the information used to fit the prior.

\paragraph{Kernel prior (KP).}
The two representations are $(z,\psi(u))$ and $z$. The first uses the supervised two-dimensional projection and the length-factor-one kernel. The auxiliary fit uses simulated oracle targets for its coefficient priors. The development criterion averages the six effect MSEs and selects a single kernel specification for all test cases. Covariance multipliers are 1 and 0.3, respectively. The mixture fitting stage maximizes mean factual log marginal likelihood over 1,024 simulated training mechanisms with eight repeats each, using L-BFGS-B for up to 80 iterations. It fits two representation logits, four noise logits and a common log scale for the variance grid $(0.25,1,4,16)$. The representation probabilities are approximately $(0.99948,0.00052)$ and the fitted variances are $(0.2476,0.9904,3.9617,15.8470)$.

\paragraph{Calibrated kernel (CK).}
The nonlinear branch uses $\psi(u)$ alone with a separate projection of standardized covariates and a length factor of two. The linear branch uses $z$. This model calibrates the covariance scales, mixture logits, noise grid scale and variance inflation along target directions for sparse outcomes. The fitted bases and coefficient means remain fixed at inference. We use the archived sparse calibration checkpoint. Its record does not establish a matched training budget with \ipfn. The timing and accuracy results compare deployment of the fitted estimators and do not isolate the effect of the optimizer or auxiliary sample size.

\paragraph{Neural response models.}
For a model that accepts a neighbor treatment vector $v$, condition on the majority state $s$ and average its predictions $\widehat y_i(t,v)$ over that conditional distribution. At treatment probability one half, each eligible binary vector has equal probability. For a model depending on $v$ only through the count $k$, the query is $\sum_k q_{ik}(s)\widehat y_i(t,k/d_i)$. These operations average predictions after evaluating any nonlinearity.

\begin{itemize}
\item \textbf{HINet.} For each of six treatment-loss weights in $\{0,0.025,0.05,0.1,0.2,0.3\}$, average held-out factual MSE over two initializations. Choose the largest weight within 10\% of the zero-weight error and refit on $O$. Each of the 13 fits uses 500 epochs, width 16 and learning rate 0.001. Enumerate assignments through degree eight. Above that degree, use 8,192 conditional samples per exposure state, with a 4,096-sample integration as a numerical diagnostic.
\item \textbf{HyperSCI.} Represent each edge by a two-node hyperedge. Fit for 1,601 epochs at learning rate 0.001 with width 32 and balance weight 0.01. Average conditional predictions using 4,096 draws per arm.
\item \textbf{Stabilized TNet.} Each of 160 base updates is followed by 50 targeted updates. We clip gradient norms at one and use a targeted learning rate of 0.001. We integrate the fitted exposure response over the exact conditional count probabilities. Treatment and exposure losses can use all assignments.
\end{itemize}
\clearpage
\subsection{Matched accuracy and computational cost}
\label{app:matched-computation}
\begin{figure}[!ht]
\centering
\includegraphics[width=\textwidth,height=.78\textheight,keepaspectratio]{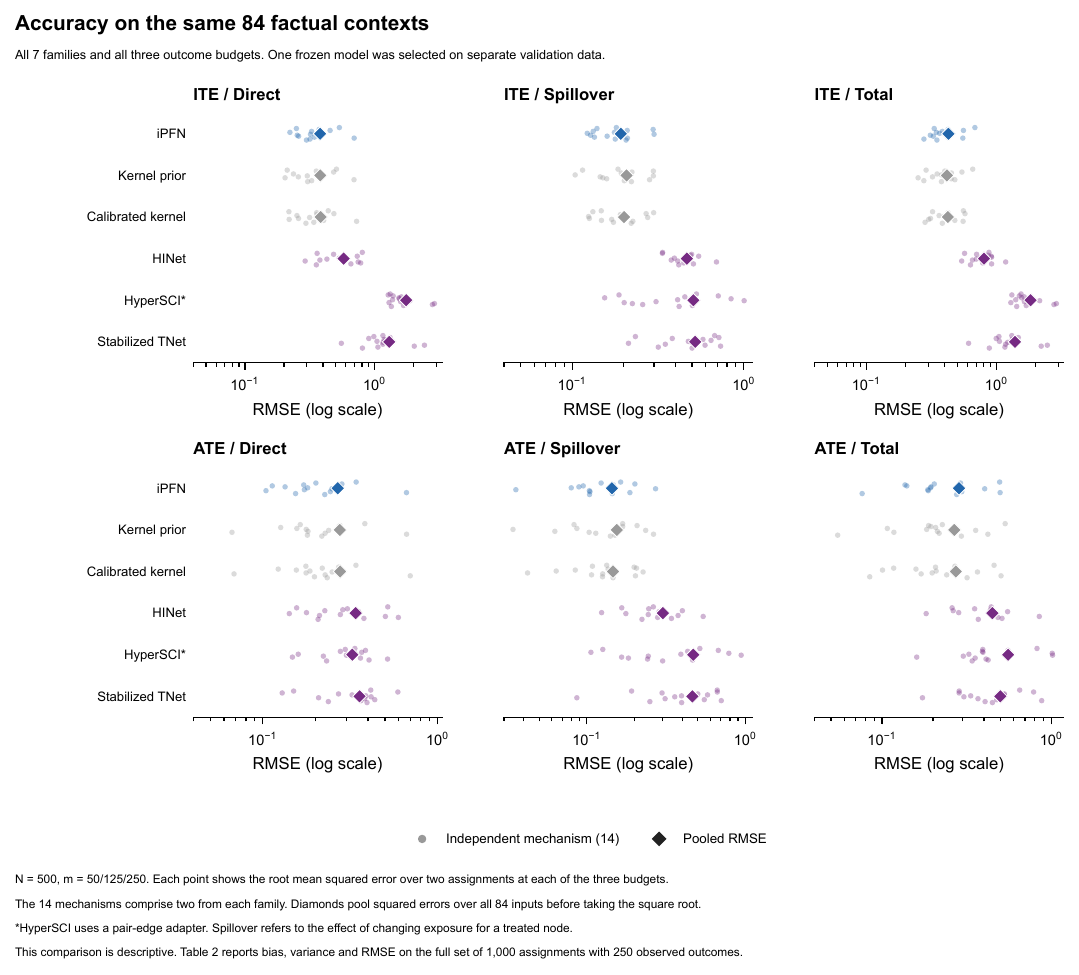}
\caption{\textbf{Matched accuracy for individual and average effects.} All seven reference families and all three observation budgets are included. Each dot shows the RMSE for one mechanism across two assignments at each budget. Diamonds show pooled RMSE across all 84 inputs.}
\label{fig:sparse-matched-accuracy}
\end{figure}

Figure~\ref{fig:sparse-matched-accuracy} uses the first two mechanisms of each family and the first two assignments per mechanism. Evaluating each assignment at all three budgets yields 84 inputs from 14 independent mechanisms. The six methods use identical inputs. We pool squared errors over the two assignments and three budgets before taking the square root.

\FloatBarrier
\paragraph{Runtime protocol.}
We time the six methods sequentially on three fixed 500-node inputs, using WS4 with $m=50$, ER4 with $m=125$ and SBM4 with $m=250$. We warm up each method on a separate input and clear the query cache before each repetition. We record 20 calls per frozen method and two full fits per neural method on each input.

\begin{figure}[!ht]
\centering
\includegraphics[width=\textwidth,height=.70\textheight,keepaspectratio]{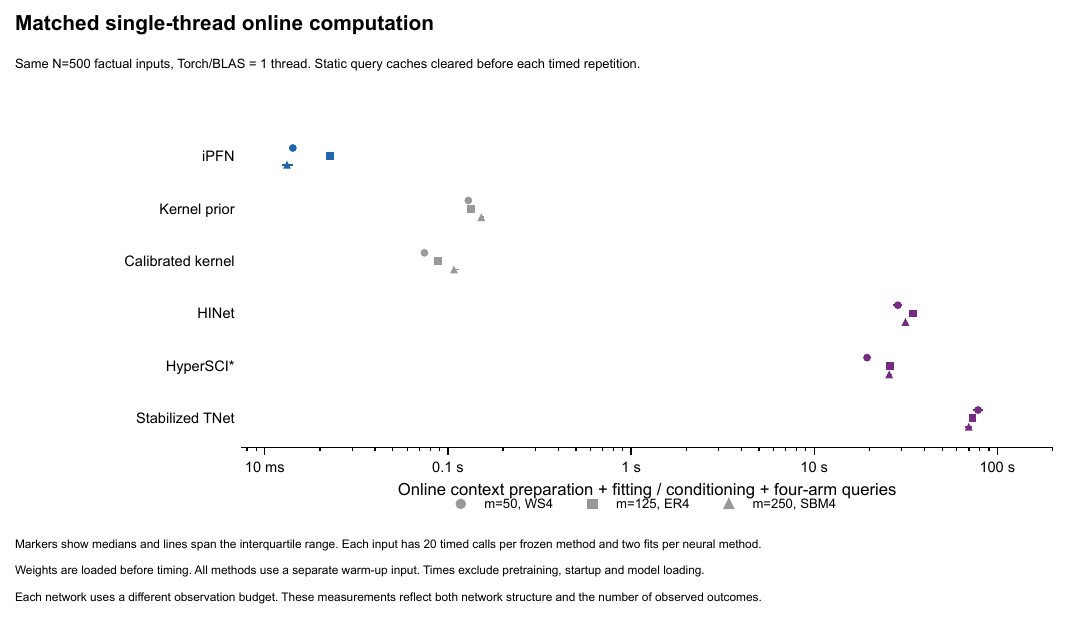}
\caption{\textbf{Matched single-thread online computation.} Markers show median time on each of three fixed 500-node inputs. Horizontal lines show interquartile ranges. Each method uses a single AMD EPYC 9T34 CPU core.}
\label{fig:sparse-matched-runtime}
\end{figure}
\FloatBarrier
\section{Empirical regional inputs and fixed transfer protocol}
\label{app:regional}

\subsection{Empirical features, representation and graph construction}
The anonymized regional panels AA and AB contain 4,800 and 19,584 time records across 10 and 17 regions. In AA we use the first five of ten observed weekdays (12--16 November 2018). In AB we use the first twelve of 24 dates (19 February--1 March 2020). For each region we average $\log(1+\mathrm{GMV})$ and $\log(1+\mathrm{calls})$ over the feature window, where GMV denotes gross merchandise value. We center and scale each coordinate across regions using the population standard deviation. We use the standardized features as fixed covariates in a new simulation. We make no assumption about when they were measured relative to historical interventions.

AA joins grid cells sharing a side. This gives a connected graph with 12 edges. AB links each cell to its two nearest neighbors in grid-index distance and symmetrizes the result, giving 20 edges and three components. Both graphs are hypotheses about interference. The region is the unit of intervention.

\paragraph{Input representation.}
Let $\xi_i$ be the standardized pair of measurements. We use the training transform from Appendix~\ref{app:prediction-training}, writing $U$ for its two orthonormal directions, $D$ for the diagonal matrix of scales and $c$ for the training mean. Every method receives
\[
 x_i=c+DU\xi_i,\qquad U^\top D^{-1}(x_i-c)=\xi_i .
\]
The 20-dimensional vector contains only two measured coordinates. Aligning them with the learned representation makes this a test of transfer to small graphs under a favorable input mapping.

\subsection{Treatment assignments and response laws}
For the nonlinear law we substitute $\xi_i$ for $z_i^{\rm sim}$ in \eqref{eq:phase6-hidden-nonlinear}. The linear law uses $(\xi_{i1},\xi_{i2},(\xi_{i1}+\xi_{i2})/\sqrt{2})$. Both use the coefficient distribution and structural equation of Appendix~\ref{app:phase6-sparse-response}. The null retains the nonlinear baseline and sets every treatment and spillover coefficient to zero. Outcome noise is standard normal. We use the regional evaluation design (seed 641101), with 64 coefficient draws for each city and law and 32 independent Bernoulli assignments and noise draws per mechanism. This gives 12,288 experiments. We score each at full observation and again with a uniform subset of $\lceil N/2\rceil$ regions, held fixed across repeats.

The null law provides a check on extrapolation from nonzero treatment effects. With five outcomes in AA and nine in AB, the predicted spillover effects have root mean squares of 0.3232 and 0.2898. The graph and covariates come from regional records, while every outcome and causal contrast in this evaluation comes from the simulator.

\subsection{Regional calibration, support and performance decomposition}
\label{app:regional-comparisons}
The exposure ridge regression uses an intercept and $(\xi_i,T_i,E_i,T_i E_i,T_i\xi_i,E_i\xi_i)$ with penalty four on all slopes. We evaluate the fitted equation at $T_i=t$ and $E_i=e_{is}$. This gives the exact arm mean for that regression because it is affine in exposure. We compare this fit with the two kernels and \ipfn at full observation (Table~\ref{tab:regional-full}).

\paragraph{Separate regional calibration.}
For the complete-outcome setting in Section~\ref{sec:regional-calibration}, we use fixed adjustments selected in a separate regional development study with 24 mechanisms and 16 assignments per setting (seed 641041). The multipliers for coefficient covariance, noise variance and nonlinear-branch odds are $(1,2,2)$ for the core predictor, $(2,2,0.5)$ for the kernel prior (KP) and $(2,2,2)$ for the calibrated kernel (CK). We recompute the Gaussian likelihood and marginal evidence using the scaled covariance and noise. We apply the same adjustments to both cities. The kernel mixture weights the adjusted arm means of KP and CK by $(0.75,0.25)$. Equation~\eqref{eq:regional-arm-ensemble} gives the joint mixture of the three adjusted components. Tables~\ref{tab:regional-full} and~\ref{tab:regional-bias} report this joint mixture as regional \ipfn. The regional versions of KP and CK appear as $K_1$ and $K_2$.

\paragraph{Bias and variance.}
Table~\ref{tab:regional-bias} decomposes the average-effect errors on the same 64 mechanisms per graph. Relative to exposure ridge, regional \ipfn reduces absolute conditional bias by 10.0--45.5\% and variance by 44.2--63.4\% across the six contrasts. Non-interference OLS predicts zero spillover and hence has zero spillover variance.
\begin{table}[!ht]\centering\small\setlength{\tabcolsep}{5pt}
\renewcommand{\arraystretch}{1.08}
\caption{\textbf{Regional bias and variance.} For each city and effect, we average absolute conditional bias and sample variance over the 64 mechanisms in Table~\ref{tab:regional-full}. Shading ranks the three estimators with bold for the minimum. OLS fixes spillover at zero. $^\dagger$Partial estimates are unranked.}\label{tab:regional-bias}
\begin{tabular}{lllrrr}\toprule
City&Effect&Method&$|\mathrm{Bias}|$&Variance&RMSE\\\midrule
AA & Direct & \ipfn & \cellcolor{blue!24}\textbf{0.273} & \cellcolor{blue!24}\textbf{0.037} & \cellcolor{blue!24}\textbf{0.395} \\
 &  & Exposure ridge & \cellcolor{blue!4}0.469 & \cellcolor{blue!4}0.068 & \cellcolor{blue!4}0.610 \\
 &  & Non-interference OLS & \makecell{0.140$^\dagger$\\{\scriptsize 2043/2048}} & \makecell{0.872$^\dagger$\\{\scriptsize 2043/2048}} & \makecell{0.937$^\dagger$\\{\scriptsize 2043/2048}} \\
\addlinespace[3pt]
AA & Spillover & \ipfn & \cellcolor{blue!24}\textbf{0.264} & \cellcolor{blue!14}0.019 & \cellcolor{blue!24}\textbf{0.344} \\
 &  & Exposure ridge & \cellcolor{blue!14}0.373 & \cellcolor{blue!4}0.042 & \cellcolor{blue!14}0.499 \\
 &  & Non-interference OLS & \cellcolor{blue!4}0.483 & \cellcolor{blue!24}\textbf{0.000} & \cellcolor{blue!4}0.593 \\
\addlinespace[3pt]
AA & Total & \ipfn & \cellcolor{blue!24}\textbf{0.424} & \cellcolor{blue!24}\textbf{0.082} & \cellcolor{blue!24}\textbf{0.596} \\
 &  & Exposure ridge & \cellcolor{blue!4}0.779 & \cellcolor{blue!4}0.147 & \cellcolor{blue!4}1.012 \\
 &  & Non-interference OLS & \makecell{0.563$^\dagger$\\{\scriptsize 2043/2048}} & \makecell{0.872$^\dagger$\\{\scriptsize 2043/2048}} & \makecell{1.147$^\dagger$\\{\scriptsize 2043/2048}} \\
\addlinespace[3pt]
AB & Direct & \ipfn & \cellcolor{blue!24}\textbf{0.227} & \cellcolor{blue!24}\textbf{0.042} & \cellcolor{blue!24}\textbf{0.357} \\
 &  & Exposure ridge & \cellcolor{blue!4}0.367 & \cellcolor{blue!4}0.075 & \cellcolor{blue!4}0.527 \\
 &  & Non-interference OLS & \makecell{0.109$^\dagger$\\{\scriptsize 2047/2048}} & \makecell{0.368$^\dagger$\\{\scriptsize 2047/2048}} & \makecell{0.613$^\dagger$\\{\scriptsize 2047/2048}} \\
\addlinespace[3pt]
AB & Spillover & \ipfn & \cellcolor{blue!24}\textbf{0.228} & \cellcolor{blue!14}0.016 & \cellcolor{blue!24}\textbf{0.314} \\
 &  & Exposure ridge & \cellcolor{blue!14}0.253 & \cellcolor{blue!4}0.044 & \cellcolor{blue!14}0.379 \\
 &  & Non-interference OLS & \cellcolor{blue!4}0.421 & \cellcolor{blue!24}\textbf{0.000} & \cellcolor{blue!4}0.517 \\
\addlinespace[3pt]
AB & Total & \ipfn & \cellcolor{blue!24}\textbf{0.375} & \cellcolor{blue!24}\textbf{0.078} & \cellcolor{blue!24}\textbf{0.542} \\
 &  & Exposure ridge & \cellcolor{blue!4}0.571 & \cellcolor{blue!4}0.160 & \cellcolor{blue!4}0.801 \\
 &  & Non-interference OLS & \makecell{0.473$^\dagger$\\{\scriptsize 2047/2048}} & \makecell{0.368$^\dagger$\\{\scriptsize 2047/2048}} & \makecell{0.837$^\dagger$\\{\scriptsize 2047/2048}} \\
\bottomrule\end{tabular}
\end{table}

\paragraph{Support.}
Treatment--exposure cells can be empty at full observation. We average available squared errors within mechanisms and weight supported mechanisms equally. Some direct contrasts are unavailable for CausalPFN and OLS.

\FloatBarrier
\section{Additional network experiments}
\label{app:network-experiments}
\subsection{Additional graph distributions}
\paragraph{General networks.}
We add six connected graphs with prescribed degree distributions. Half the nodes have degree $k-s$ and half have degree $k+s$, with $k\in\{4,8\}$ and $s/k\in\{0,1/4,1/2\}$. A Havel--Hakimi construction, degree-preserving component joins and 20 edge-switch proposals per edge yield a connected simple graph. Six further ring-based ER configurations vary expected degree over $2,4,\ldots,12$. The remaining four configurations comprise a star, two geometric graphs and a complete graph. The geometric graphs join the $9N$ closest pairs among uniform or clustered points in the unit square, redrawing layouts with isolated nodes.

\paragraph{Partial interference.}
We randomly partition the nodes into equally sized groups. Each group forms a clique, with no edges between groups. The feasible group sizes divide $N$ and leave at least two groups. Among sizes $5,10,20,50,100$, the largest is reserved for evaluation and yields five groups. Treatments are assigned to individuals independently within and across groups.

\paragraph{Bipartite networks.}
The smaller side contains approximately one half, three eighths or one quarter of the nodes. We first connect each node of the larger side to a node on the smaller side, cycling through a random ordering of the latter. We then sample unused cross-side pairs without replacement until the graph has $2N$ edges and randomly permute the nodes. The same response law and treatment probabilities apply to both sides. The quarter-size partition is reserved for testing.

\FloatBarrier
\subsection{Effects across network structures}
\label{app:paired-transfer}
\label{app:structures}
\paragraph{Test networks.}
Table~\ref{tab:graph-extensions-summary} uses the same assignments at all three budgets. The common-prediction and matched-estimator comparisons use 50 observed outcomes per network. The 23 general network configurations include the seven reference families and 16 additional configurations. Each additional configuration supplies 32 mechanisms with 12 assignments each. This gives 596 general network mechanisms and 7,144 assignments in total. The five group sizes supply 160 mechanisms with 1,920 assignments and the three bipartitions supply 96 mechanisms with 1,152 assignments. In total, we evaluate 852 mechanisms on 10,216 assignments. These totals count the seven reference families once.

We first average squared errors across assignments within each configuration. We then weight distinct graph and response distributions equally within a setting and take the square root. The two specifications of the same degree-four ER distribution share one distribution weight. We report the two reserved configurations separately in Table~\ref{tab:graph-extensions-summary}. Each uses 32 mechanisms and 384 assignments.

\paragraph{Value of individual predictions.}
\label{app:personal}
For each assignment the common prediction at every node is $N^{-1}\sum_i\widehat\tau_i$. We compute this quantity using all 500 predictions even when evaluating the 450 unobserved nodes. The comparison therefore changes only the individual variation in predictions. Both rules use the same observed outcomes. For unobserved nodes, individual predictions reduce total-effect RMSE from 0.5548 to 0.4777 on general networks, from 0.4562 to 0.3863 under partial interference and from 0.5633 to 0.4736 on bipartite networks.
\begin{table}[!ht]
\centering
\caption{\textbf{\ipfn RMSE across 31 configurations.} At each budget $m$, we use the same 10,216 assignments across 852 mechanisms. Parentheses give configuration counts. The last three columns score individual effects on the $500-m$ nodes without observed outcomes. The final two rows isolate configurations excluded from pretraining and validation.}
\label{tab:graph-extensions-summary}
\begingroup
\footnotesize
\setlength{\tabcolsep}{3pt}
\renewcommand{\arraystretch}{1.08}
\begin{tabular*}{\linewidth}{@{\extracolsep{\fill}}lr*{9}{r}@{}}
\toprule
 &  & \multicolumn{3}{c}{Individual effects} & \multicolumn{3}{c}{Average effects} & \multicolumn{3}{c}{Unobserved nodes} \\
\cmidrule(lr){3-5}\cmidrule(lr){6-8}\cmidrule(lr){9-11}
Setting & $m$ & Direct & Spillover & Total & Direct & Spillover & Total & Direct & Spillover & Total \\
\midrule
General networks (23) & 50 & 0.3771 & 0.2730 & 0.4769 & 0.2762 & 0.2255 & 0.3506 & 0.3777 & 0.2733 & 0.4777 \\
 & 125 & 0.2932 & 0.2479 & 0.3874 & 0.1943 & 0.2019 & 0.2683 & 0.2941 & 0.2482 & 0.3886 \\
 & 250 & 0.2381 & 0.2299 & 0.3293 & 0.1448 & 0.1856 & 0.2208 & 0.2392 & 0.2301 & 0.3308 \\
\midrule
Partial interference (5) & 50 & 0.3430 & 0.1472 & 0.3858 & 0.2495 & 0.1230 & 0.2846 & 0.3434 & 0.1474 & 0.3863 \\
 & 125 & 0.2587 & 0.1262 & 0.2944 & 0.1702 & 0.1015 & 0.1983 & 0.2594 & 0.1263 & 0.2952 \\
 & 250 & 0.2037 & 0.1094 & 0.2340 & 0.1237 & 0.0839 & 0.1451 & 0.2049 & 0.1092 & 0.2353 \\
\midrule
Bipartite networks (3) & 50 & 0.3501 & 0.2971 & 0.4731 & 0.2518 & 0.2109 & 0.3359 & 0.3503 & 0.2971 & 0.4736 \\
 & 125 & 0.2635 & 0.2437 & 0.3548 & 0.1714 & 0.1583 & 0.2223 & 0.2634 & 0.2436 & 0.3555 \\
 & 250 & 0.2135 & 0.2072 & 0.2861 & 0.1290 & 0.1256 & 0.1634 & 0.2135 & 0.2081 & 0.2869 \\
\midrule
\multicolumn{11}{l}{\textbf{Held-out configurations}}\\
5 groups of 100 nodes & 50 & 0.3307 & 0.0543 & 0.3434 & 0.2496 & 0.0467 & 0.2567 & 0.3319 & 0.0544 & 0.3447 \\
Bipartite, $125+375$ & 50 & 0.3348 & 0.3229 & 0.4683 & 0.2464 & 0.2159 & 0.3259 & 0.3350 & 0.3223 & 0.4684 \\
\bottomrule
\end{tabular*}
\endgroup
\end{table}

\FloatBarrier
\paragraph{Matched estimators.}
We evaluate the five controls from panel A of Table~\ref{tab:compact-named-effects} on all 3,072 assignments across the five group sizes and three bipartitions. For each assignment the methods receive the same graph, covariates, treatment allocation, observed set and factual outcomes. We use cliques of size 5, 10, 20, 50 or 100. The two sides of the bipartite graphs contain 250 and 250 nodes, 188 and 312 nodes, or 125 and 375 nodes. Each configuration contributes 32 mechanisms, with 12 assignments for each mechanism. We give all configurations within each setting equal weight. Table~\ref{tab:ite-transfer} reports individual and average effect errors. Restricting individual effects to the 450 unobserved nodes leaves \ipfn first in all six pooled comparisons.

\begin{table}[!ht]\centering\footnotesize\setlength{\tabcolsep}{3.5pt}
\renewcommand{\arraystretch}{1.08}
\caption{\textbf{Partial interference and bipartite networks.} RMSE uses 50 observed outcomes per 500-node graph. The five group sizes and three bipartitions receive equal weight within their respective settings. Shading ranks the six methods within each panel and column. Bold marks the minimum. $^*$HyperSCI uses pairs as hyperedges.}\label{tab:ite-transfer}
\begin{tabular}{lcccccc}\toprule
&\multicolumn{3}{c}{Partial interference}&\multicolumn{3}{c}{Bipartite networks}\\
\cmidrule(lr){2-4}\cmidrule(lr){5-7}
Method&Direct&Spillover&Total&Direct&Spillover&Total\\\midrule
\multicolumn{7}{l}{\textbf{A. Individual effects}}\\\addlinespace[2pt]
\ipfn & \cellcolor{blue!24}\makebox[.099\linewidth][c]{\textbf{0.3430}} & \cellcolor{blue!24}\makebox[.099\linewidth][c]{\textbf{0.1472}} & \cellcolor{blue!24}\makebox[.099\linewidth][c]{\textbf{0.3858}} & \cellcolor{blue!24}\makebox[.099\linewidth][c]{\textbf{0.3501}} & \cellcolor{blue!24}\makebox[.099\linewidth][c]{\textbf{0.2971}} & \cellcolor{blue!24}\makebox[.099\linewidth][c]{\textbf{0.4731}} \\
Kernel prior & \cellcolor{blue!20}\makebox[.099\linewidth][c]{0.3554} & \cellcolor{blue!16}\makebox[.099\linewidth][c]{0.1635} & \cellcolor{blue!20}\makebox[.099\linewidth][c]{0.4084} & \cellcolor{blue!16}\makebox[.099\linewidth][c]{0.3672} & \cellcolor{blue!16}\makebox[.099\linewidth][c]{0.3160} & \cellcolor{blue!16}\makebox[.099\linewidth][c]{0.5024} \\
Calibrated kernel & \cellcolor{blue!16}\makebox[.099\linewidth][c]{0.3601} & \cellcolor{blue!20}\makebox[.099\linewidth][c]{0.1583} & \cellcolor{blue!16}\makebox[.099\linewidth][c]{0.4095} & \cellcolor{blue!20}\makebox[.099\linewidth][c]{0.3666} & \cellcolor{blue!20}\makebox[.099\linewidth][c]{0.3122} & \cellcolor{blue!20}\makebox[.099\linewidth][c]{0.4981} \\
HINet & \cellcolor{blue!12}\makebox[.099\linewidth][c]{0.5241} & \cellcolor{blue!8}\makebox[.099\linewidth][c]{0.3310} & \cellcolor{blue!12}\makebox[.099\linewidth][c]{0.6576} & \cellcolor{blue!12}\makebox[.099\linewidth][c]{0.5266} & \cellcolor{blue!12}\makebox[.099\linewidth][c]{0.5010} & \cellcolor{blue!12}\makebox[.099\linewidth][c]{0.7930} \\
HyperSCI$^*$ & \cellcolor{blue!4}\makebox[.099\linewidth][c]{1.8574} & \cellcolor{blue!12}\makebox[.099\linewidth][c]{0.2617} & \cellcolor{blue!4}\makebox[.099\linewidth][c]{1.8815} & \cellcolor{blue!4}\makebox[.099\linewidth][c]{1.9439} & \cellcolor{blue!8}\makebox[.099\linewidth][c]{0.5094} & \cellcolor{blue!4}\makebox[.099\linewidth][c]{2.0218} \\
Stabilized TNet & \cellcolor{blue!8}\makebox[.099\linewidth][c]{1.2433} & \cellcolor{blue!4}\makebox[.099\linewidth][c]{0.5198} & \cellcolor{blue!8}\makebox[.099\linewidth][c]{1.2940} & \cellcolor{blue!8}\makebox[.099\linewidth][c]{1.1616} & \cellcolor{blue!4}\makebox[.099\linewidth][c]{0.7065} & \cellcolor{blue!8}\makebox[.099\linewidth][c]{1.3175} \\
\midrule
\multicolumn{7}{l}{\textbf{B. Average effects}}\\\addlinespace[2pt]
\ipfn & \cellcolor{blue!24}\makebox[.099\linewidth][c]{\textbf{0.2495}} & \cellcolor{blue!24}\makebox[.099\linewidth][c]{\textbf{0.1230}} & \cellcolor{blue!24}\makebox[.099\linewidth][c]{\textbf{0.2846}} & \cellcolor{blue!24}\makebox[.099\linewidth][c]{\textbf{0.2518}} & \cellcolor{blue!24}\makebox[.099\linewidth][c]{\textbf{0.2109}} & \cellcolor{blue!24}\makebox[.099\linewidth][c]{\textbf{0.3359}} \\
Kernel prior & \cellcolor{blue!20}\makebox[.099\linewidth][c]{0.2518} & \cellcolor{blue!16}\makebox[.099\linewidth][c]{0.1394} & \cellcolor{blue!16}\makebox[.099\linewidth][c]{0.2965} & \cellcolor{blue!16}\makebox[.099\linewidth][c]{0.2580} & \cellcolor{blue!20}\makebox[.099\linewidth][c]{0.2241} & \cellcolor{blue!16}\makebox[.099\linewidth][c]{0.3458} \\
Calibrated kernel & \cellcolor{blue!16}\makebox[.099\linewidth][c]{0.2524} & \cellcolor{blue!20}\makebox[.099\linewidth][c]{0.1339} & \cellcolor{blue!20}\makebox[.099\linewidth][c]{0.2920} & \cellcolor{blue!20}\makebox[.099\linewidth][c]{0.2576} & \cellcolor{blue!16}\makebox[.099\linewidth][c]{0.2247} & \cellcolor{blue!20}\makebox[.099\linewidth][c]{0.3447} \\
HINet & \cellcolor{blue!12}\makebox[.099\linewidth][c]{0.3989} & \cellcolor{blue!8}\makebox[.099\linewidth][c]{0.2920} & \cellcolor{blue!8}\makebox[.099\linewidth][c]{0.5146} & \cellcolor{blue!12}\makebox[.099\linewidth][c]{0.3834} & \cellcolor{blue!12}\makebox[.099\linewidth][c]{0.3455} & \cellcolor{blue!12}\makebox[.099\linewidth][c]{0.5615} \\
HyperSCI$^*$ & \cellcolor{blue!8}\makebox[.099\linewidth][c]{0.4358} & \cellcolor{blue!12}\makebox[.099\linewidth][c]{0.2443} & \cellcolor{blue!12}\makebox[.099\linewidth][c]{0.5098} & \cellcolor{blue!8}\makebox[.099\linewidth][c]{0.4377} & \cellcolor{blue!8}\makebox[.099\linewidth][c]{0.4280} & \cellcolor{blue!4}\makebox[.099\linewidth][c]{0.6321} \\
Stabilized TNet & \cellcolor{blue!4}\makebox[.099\linewidth][c]{0.4717} & \cellcolor{blue!4}\makebox[.099\linewidth][c]{0.5101} & \cellcolor{blue!4}\makebox[.099\linewidth][c]{0.5656} & \cellcolor{blue!4}\makebox[.099\linewidth][c]{0.4471} & \cellcolor{blue!4}\makebox[.099\linewidth][c]{0.5471} & \cellcolor{blue!8}\makebox[.099\linewidth][c]{0.6125} \\
\bottomrule\end{tabular}
\end{table}

Across the eight configurations and three effects, \ipfn has the lowest individual RMSE in 22 of 24 comparisons. For spillovers with 50 and 100 nodes per group, the calibrated kernel has lower RMSE by 0.0014 and 0.0008, respectively.
\FloatBarrier
\subsection{Transfer to two empirical network topologies}
\label{app:social}

\paragraph{Which parts of these experiments are empirical?}
We use the unweighted adjacency of the karate club network \citep{zachary1977information} with 34 nodes and 78 edges and the bipartite attendance network of \citet{davis1941deep} with 32 nodes and 89 edges, as distributed in NetworkX. We discard names, edge weights and node attributes. In the bipartite network both people and events serve as randomized units in the simulation. The graph is fixed throughout each panel. No historical outcomes or interventions enter the analysis.

We sample 64 independent mechanisms per graph and 12 assignments per mechanism. Covariates follow \eqref{eq:phase6-population-covariates}. For each draw, the reference and weighted laws use identical covariates, assignments, nested observation sets and noise. The reference law uses the shared nonlinear features and \eqref{eq:sparse-main-dgp}. The weighted law below instead uses six raw covariates and a nonlinear dose. The estimator sees only the unweighted graph and the usual factual inputs.

\paragraph{Weighted response and exact arm means.}
Let $w_{ij}$ be proportional to $A_{ij}\exp\{0.6\tanh(X_{j6})\}$ with each row summing to one. Write $L_i=\sum_j w_{ij}T_j$. The second response law is
\[
 y_i(\vect T)=0.5(X_{i1}+X_{i2})+T_i(0.6+0.5\tanh X_{i3})
   +(0.6+0.5\sin X_{i4}+0.25T_i\tanh X_{i5})L_i^2 .
\]
We add independent standard normal noise. Let $H_i=\sum_j w_{ij}^2$. Conditional on $K_i=k$, each neighbor is treated with probability $k/d_i$, and each pair with probability $k(k-1)/[d_i(d_i-1)]$. Expanding the square gives
\[
 \E[L_i^2\mid K_i=k]=H_i\frac{k}{d_i}
       +(1-H_i)\frac{k(k-1)}{d_i(d_i-1)} ,
\]
where the second term vanishes at degree one. Weight these values by $q_{ik}(s)$ to obtain the arm means. We checked the expression by enumeration for all nodes of degree at most six.
\begin{table}[!ht]\centering\footnotesize\setlength{\tabcolsep}{3.5pt}
\renewcommand{\arraystretch}{1.08}
\caption{\textbf{Individual effects on two empirical networks.} We report RMSE on nodes without observed outcomes for $m=16$. Each graph uses 64 mechanisms and 12 assignments per mechanism. Bold marks the lowest RMSE in each column and panel.}\label{tab:social}
\begin{tabular}{lcccccc}\toprule
&\multicolumn{3}{c}{Karate club (34 nodes)}&\multicolumn{3}{c}{Attendance (32 nodes)}\\
\cmidrule(lr){2-4}\cmidrule(lr){5-7}
Method&Direct&Spillover&Total&Direct&Spillover&Total\\\midrule
\multicolumn{7}{l}{\textbf{A. Reference response}}\\\addlinespace[2pt]
\ipfn & \cellcolor{blue!4}\makebox[.099\linewidth][c]{0.5028} & \cellcolor{blue!24}\makebox[.099\linewidth][c]{\textbf{0.3590}} & \cellcolor{blue!24}\makebox[.099\linewidth][c]{\textbf{0.6720}} & \cellcolor{blue!24}\makebox[.099\linewidth][c]{\textbf{0.4953}} & \cellcolor{blue!24}\makebox[.099\linewidth][c]{\textbf{0.2696}} & \cellcolor{blue!24}\makebox[.099\linewidth][c]{\textbf{0.6177}} \\
Kernel prior & \cellcolor{blue!24}\makebox[.099\linewidth][c]{\textbf{0.4919}} & \cellcolor{blue!4}\makebox[.099\linewidth][c]{0.3952} & \cellcolor{blue!4}\makebox[.099\linewidth][c]{0.6860} & \cellcolor{blue!14}\makebox[.099\linewidth][c]{0.5068} & \cellcolor{blue!4}\makebox[.099\linewidth][c]{0.2864} & \cellcolor{blue!4}\makebox[.099\linewidth][c]{0.6448} \\
Calibrated kernel & \cellcolor{blue!14}\makebox[.099\linewidth][c]{0.5005} & \cellcolor{blue!14}\makebox[.099\linewidth][c]{0.3711} & \cellcolor{blue!14}\makebox[.099\linewidth][c]{0.6775} & \cellcolor{blue!4}\makebox[.099\linewidth][c]{0.5069} & \cellcolor{blue!14}\makebox[.099\linewidth][c]{0.2768} & \cellcolor{blue!14}\makebox[.099\linewidth][c]{0.6358} \\
\midrule
\multicolumn{7}{l}{\textbf{B. Weighted response}}\\\addlinespace[2pt]
\ipfn & \cellcolor{blue!14}\makebox[.099\linewidth][c]{0.3874} & \cellcolor{blue!24}\makebox[.099\linewidth][c]{\textbf{0.2844}} & \cellcolor{blue!24}\makebox[.099\linewidth][c]{\textbf{0.5230}} & \cellcolor{blue!14}\makebox[.099\linewidth][c]{0.3867} & \cellcolor{blue!24}\makebox[.099\linewidth][c]{\textbf{0.2030}} & \cellcolor{blue!24}\makebox[.099\linewidth][c]{\textbf{0.4782}} \\
Kernel prior & \cellcolor{blue!24}\makebox[.099\linewidth][c]{\textbf{0.3743}} & \cellcolor{blue!4}\makebox[.099\linewidth][c]{0.3527} & \cellcolor{blue!4}\makebox[.099\linewidth][c]{0.5674} & \cellcolor{blue!24}\makebox[.099\linewidth][c]{\textbf{0.3840}} & \cellcolor{blue!4}\makebox[.099\linewidth][c]{0.2461} & \cellcolor{blue!4}\makebox[.099\linewidth][c]{0.5116} \\
Calibrated kernel & \cellcolor{blue!4}\makebox[.099\linewidth][c]{0.3906} & \cellcolor{blue!14}\makebox[.099\linewidth][c]{0.3148} & \cellcolor{blue!14}\makebox[.099\linewidth][c]{0.5504} & \cellcolor{blue!4}\makebox[.099\linewidth][c]{0.3927} & \cellcolor{blue!14}\makebox[.099\linewidth][c]{0.2258} & \cellcolor{blue!14}\makebox[.099\linewidth][c]{0.5019} \\
\bottomrule\end{tabular}
\end{table}

Table~\ref{tab:social} reports individual effects for nodes without observed outcomes. Under both response laws, \ipfn has lower spillover and total-effect RMSE than either kernel on both networks. For direct effects the kernel prior has lower RMSE on the karate club network under both laws and on the attendance network under the weighted law.

\end{document}